\pdfoutput=1
\documentclass[10pt,letterpaper]{article}

\usepackage[T1]{fontenc}
\usepackage[utf8]{inputenc}
\usepackage{amsmath}
\usepackage{newtxtext,newtxmath}
\usepackage{microtype}

\usepackage[margin=0.88in, headheight=20pt]{geometry}
\usepackage{fancyhdr}
\usepackage{titlesec}
\usepackage{setspace}
\usepackage{graphicx}
\usepackage{booktabs}
\usepackage{longtable}
\usepackage{tabularx}
\usepackage{array}
\usepackage{multirow}
\usepackage{makecell}
\usepackage[table]{xcolor}
\usepackage{enumitem}
\usepackage[font=small,labelfont=bf,labelsep=period,justification=raggedright,singlelinecheck=false]{caption}

\usepackage[numbers,sort&compress]{natbib}
\usepackage[
  colorlinks=true,
  linkcolor=linkblue,
  citecolor=linkblue,
  urlcolor=linkblue,
  pdftitle={A unified model for multitracer PET-only brain parcellation and quantification},
  pdfauthor={Cheng Tang, Hanyi Fang, Xun Sun, Xiaoli Lan, et al.}
]{hyperref}

\definecolor{accent}{RGB}{24, 78, 119}
\definecolor{linkblue}{RGB}{22, 96, 152}
\definecolor{boxbg}{RGB}{245, 248, 251}
\definecolor{rowtint}{RGB}{238, 243, 248}
\definecolor{muted}{RGB}{85, 92, 102}

\titleformat{\section}{\large\bfseries\color{accent}}{\thesection.}{0.55em}{}
\titleformat{\subsection}{\normalsize\bfseries\color{black!90}}{\thesubsection}{0.55em}{}
\titlespacing*{\section}{0pt}{14pt plus 3pt minus 2pt}{5pt plus 1pt}
\titlespacing*{\subsection}{0pt}{10pt plus 2pt minus 2pt}{3pt plus 1pt}

\renewcommand{\headrulewidth}{0.4pt}
\renewcommand{\headrule}{\hbox to\headwidth{\color{black!15}\leaders\hrule height \headrulewidth\hfill}}

\newsavebox{\ctxbox}
\newenvironment{contextbox}[1]{%
  \par\vspace{8pt}\noindent
  \begingroup\setlength{\fboxsep}{8pt}%
  \begin{lrbox}{\ctxbox}%
    \begin{minipage}{\dimexpr\textwidth-2\fboxsep\relax}%
      \vspace{2pt}%
      {\normalsize\bfseries\color{accent}#1}\par\vspace{4pt}%
      \small
}{%
      \vspace{2pt}%
    \end{minipage}%
  \end{lrbox}%
  \colorbox{boxbg}{\usebox{\ctxbox}}%
  \endgroup
  \par\vspace{10pt}%
}

\begin{document}
\thispagestyle{plain}

\begin{flushleft}
{\LARGE\bfseries\color{accent} A unified model for multitracer PET-only brain parcellation and quantification\par}
\vspace{10pt}
{\normalsize
Cheng Tang, MD\textsuperscript{1,2,3,$\ddagger$};
Hanyi Fang, MD, PhD\textsuperscript{1,2,3,$\ddagger$};
Anqi Tang, MBBS\textsuperscript{1,2,3};
Mengyu Wan, MBBS\textsuperscript{1,2,3};
Weiwei Ruan, PhD\textsuperscript{1,2,3};
Yongkang Gai, PhD\textsuperscript{1,2,3};
Jian Rong, PhD\textsuperscript{1,2,3};
Zhihou Liang, MD, PhD\textsuperscript{4};
Ying Su, MD, PhD\textsuperscript{4};
Dong Zhang, PhD\textsuperscript{5};
Junyi Wang, MEng\textsuperscript{5};
Kuangyu Shi, PhD\textsuperscript{6};
Fang Xie, PhD\textsuperscript{7};
Xun Sun, MD, PhD\textsuperscript{1,2,3,$\dagger$};
Xiaoli Lan, MD, PhD\textsuperscript{1,2,3,$\dagger$}
\par}
\vspace{3pt}
{\small\textit{for the Alzheimer's Disease Neuroimaging Initiative}\textsuperscript{*}\par}
\vspace{8pt}
{\footnotesize\color{black!85}
\textsuperscript{1}~Department of Nuclear Medicine, Union Hospital, Tongji Medical College, Huazhong University of Science and Technology, Wuhan, China\\
\textsuperscript{2}~Hubei Key Laboratory of Molecular Imaging, Wuhan, China\\
\textsuperscript{3}~Key Laboratory of Biological Targeted Therapy, the Ministry of Education, Wuhan, China\\
\textsuperscript{4}~Department of Neurology, Union Hospital, Tongji Medical College, Huazhong University of Science and Technology, Wuhan, China\\
\textsuperscript{5}~Ant Group, Hangzhou, China\\
\textsuperscript{6}~Department of Nuclear Medicine, Inselspital, Bern University Hospital, University of Bern, Bern, Switzerland\\
\textsuperscript{7}~Department of Nuclear Medicine \& PET Center, Huashan Hospital, Fudan University, Shanghai, China
\par}
\vspace{6pt}
{\footnotesize\color{muted}
\textsuperscript{$\ddagger$}~Cheng Tang and Hanyi Fang contributed equally to this work.\\
\textsuperscript{$\dagger$}~Xun Sun and Xiaoli Lan are co-senior authors and corresponding authors.\\
\textbf{Correspondence:} Xun Sun, MD, PhD (\href{mailto:xun_sun@hust.edu.cn}{xun\_sun@hust.edu.cn}) and Xiaoli Lan, MD, PhD (\href{mailto:xiaoli_lan@hust.edu.cn}{xiaoli\_lan@hust.edu.cn}), Department of Nuclear Medicine, Union Hospital, Tongji Medical College, Huazhong University of Science and Technology, No.~1277 Jiefang Avenue, Wuhan 430022, China.\\
\textsuperscript{*}~Data used in preparation of this article were obtained from the Alzheimer's Disease Neuroimaging Initiative (ADNI) database (\href{https://adni.loni.usc.edu}{adni.loni.usc.edu}). ADNI investigators contributed to the design and implementation of ADNI and/or provided data but did not participate in analysis or writing of this report. A complete listing of ADNI investigators is available at \url{https://adni.loni.usc.edu/wp-content/uploads/how_to_apply/ADNI_Acknowledgement_List.pdf}.
\par}
\end{flushleft}

\vspace{4pt}
\noindent{\color{accent!40}\rule{\textwidth}{0.8pt}}
\vspace{4pt}

\section*{Abstract}

\textbf{INTRODUCTION:} Regional brain PET quantification supports evaluation of Alzheimer's disease (AD) and other neurodegenerative disorders, yet typically requires paired structural MRI. We developed DCCC Seg, a unified PET-only whole-brain parcellation model, and evaluated its quantitative and clinical performance.

\textbf{METHODS:} We analyzed 3,155 local PET/MR scans and multicenter Alzheimer's Disease Neuroimaging Initiative (ADNI) cohorts spanning 13 tracers across six pathways (glucose metabolism, dopamine transporters [DAT], amyloid-$\beta$, tau, amino acid transport, and neuroinflammation). Nine methods were benchmarked against quality-controlled MRI references in internal (\textit{n} = 629), unseen-tracer (\textit{n} = 88), and combined ADNI (\textit{n} = 1,632; 1,115 participants; median age, 73 years [IQR, 68--78]) cohorts. Clinical utility was compared with PET-only registration (DCCC Morph) across AD staging, cerebrospinal fluid (CSF) concordance, frontotemporal dementia (FTD) differentiation, DAT reporting, and longitudinal tracking.

\textbf{RESULTS:} DCCC Seg achieved the lowest regional uptake error across cohorts: 1.98\% internally (Dice similarity coefficient [DSC], 0.72), 3.04\% on unseen tracers (DSC, 0.62), and 3.97\% in ADNI (DSC, 0.60), matching MRI-assisted SynthMorph-MR (4.39\%) externally and the FDG-specific model (FDG-NeuroSegmenter) on ADNI \textsuperscript{18}F-FDG (3.60\% vs 4.05\%). It strengthened ADNI \textsuperscript{18}F-FDG discrimination (AUC, 0.71 vs 0.68; \textit{P} = .004), \textsuperscript{18}F-florbetapir-CSF A$\beta$\textsubscript{42} concordance ($\rho$, $-$0.62 vs $-$0.60; \textit{P} = .004; \textit{n} = 800), and longitudinal \textsuperscript{18}F-florbetapir tracking (54.6\% vs 50.6\% increasing SUVr; \textit{P} = .008), while matching DAT reports (AUC, 0.97--1.00) with comparable CSF p-tau (\textit{P} = .12) and FTD-versus-AD (\textit{P} = .14) results.

\textbf{DISCUSSION:} DCCC Seg enables accurate, multitracer MRI-free brain PET quantification, strengthening key diagnostic and CSF biomarker endpoints whenever structural MRI is unavailable.

\noindent \textbf{Keywords:} brain PET; MRI-free quantification; anatomical parcellation; Alzheimer's disease; multitracer generalization; cerebrospinal fluid biomarkers

\begin{contextbox}{Research in Context}
\textbf{Systematic review:} We searched PubMed for studies on MRI-free brain PET quantification, multitracer spatial normalization, and deep learning PET segmentation. Existing MRI-free solutions rely either on population templates vulnerable to atrophy or on single-tracer networks limited to \textsuperscript{18}F-FDG or amyloid PET, leaving unresolved whether one native-space model can quantify diverse radiotracers without paired MRI.

\textbf{Interpretation:} Across 13 radiotracers and 1,632 multicenter ADNI scans, DCCC Seg outperformed all PET-only comparators and matched MRI-assisted atlas propagation in external multicenter testing, while generalizing to unseen molecular targets and strengthening external \textsuperscript{18}F-FDG discrimination and \textsuperscript{18}F-florbetapir concordance with CSF A$\beta$\textsubscript{42}.

\textbf{Future directions:} Prospective integration into routine clinical reporting and multicenter trials, expanded second-generation tau PET training, and temporally regularized longitudinal designs will further broaden MRI-free quantitative PET deployment.

\end{contextbox}
\section{Introduction}
Molecular neuroimaging with PET plays a central role across neurodegenerative and neurological disorders, capturing cerebral glucose metabolism, presynaptic dopaminergic integrity, amyloid-$\beta$ plaques, and tau pathology across Alzheimer's disease (AD), frontotemporal dementia (FTD), and parkinsonian syndromes. As clinical practice guidelines mature and anti-amyloid disease-modifying therapies enter routine care \cite{ref1,ref2,ref3,ref4,ref5,ref6}, regional PET quantification is shifting from a research metric to an operational requirement for diagnosis, staging, and therapeutic monitoring, exemplified by standardized scales such as Centiloid and CenTauR \cite{ref7,ref8,ref9,ref10,ref11}. Obtaining these regional measurements conventionally requires a co-registered T1-weighted MRI for anatomical parcellation \cite{ref12,ref13}. Yet in routine clinical care and retrospective multicenter archives, paired structural MRI is frequently absent because of metallic implants, claustrophobia, motion degradation, or standalone PET/CT acquisition.

Without MRI, quantification usually falls back on atlas-based spatial normalization, which warps each PET volume onto a population template; in older and cognitively impaired patients, however, marked cortical atrophy, ventricular enlargement, and focal uptake abnormalities violate template assumptions and introduce systematic sampling error \cite{ref12,ref14,ref15}. Native-space deep learning segmentation avoids template warping altogether by delineating individualized anatomy directly from PET. Existing MRI-free pipelines have shown promise through tracer-specific amyloid or tau templates \cite{ref12,ref13} and dedicated networks for \textsuperscript{18}F-FDG \cite{ref16} or amyloid PET \cite{ref17}. Because differential diagnosis across AD, FTD, and parkinsonian syndromes increasingly spans multiple radiotracers as new radioligands enter clinical trials, single-tracer solutions fragment workflows and fail outside their training domain. Whether a single neural network trained jointly across distinct molecular distributions can learn tracer-invariant cerebral geometry, and thereby quantify both seen and unseen PET tracers without MRI, has not been established.

For an MRI-free parcellation model to support clinical practice, geometric accuracy must translate into reliable regional uptake measurement and robust downstream performance across scanners, disease stages, and degrees of cortical atrophy \cite{ref18,ref19,ref20}. Here, we developed DCCC Seg, a unified three-dimensional PET-only whole-brain parcellation model trained with quality-controlled MRI supervision across seven radiotracers and evaluated across 13 tracers covering six biological pathways. We benchmarked DCCC Seg against eight MRI-assisted and PET-only methods in WHUH internal, WHUH unseen-tracer, and multicenter Alzheimer's Disease Neuroimaging Initiative (ADNI) cohorts (1,632 external scans), probed how multitracer exposure drives cross-tracer generalization, and evaluated downstream utility across AD staging, cerebrospinal fluid (CSF) biomarker concordance, FTD versus AD differentiation, clinical dopamine-transporter (DAT) reporting, and longitudinal standardized uptake value ratio (SUVr) tracking.
\section{Methods}
\subsection{Study Design and Cohorts}
\begin{figure}[htbp]
\centering
\includegraphics[width=0.96\textwidth,height=0.78\textheight,keepaspectratio]{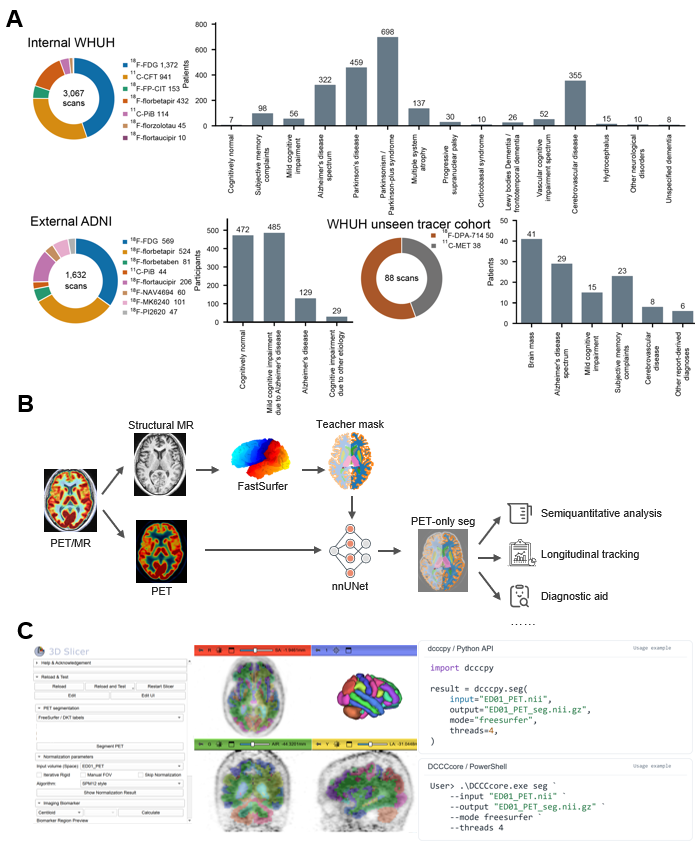}
\caption{\textbf{Study cohorts, PET-only brain segmentation workflow, and software deployment of DCCC Seg.} \textbf{(A)}~Radiotracer and diagnostic distributions in the WHUH development and internal test sets, the WHUH unseen-tracer cohort, and the external ADNI test cohort. Donut charts display radiotracer proportions and bar charts summarize clinical diagnostic categories. \textbf{(B)}~Overview of the DCCC Seg framework. Quality-controlled FastSurfer parcellations from paired T1-weighted MRI supervise a three-dimensional nnU-Net v2 model. At inference, DCCC Seg parcellates native PET images directly without MRI, enabling regional uptake quantification, biomarker concordance, clinical discrimination, and longitudinal tracking. \textbf{(C)}~Software deployment across three interfaces: a 3D Slicer plugin (DCCCSlicer) for interactive visual review, a command-line interface (DCCCcore), and a Python package (dcccpy) for batch processing and automated workflows.}
\label{fig:overview}
\end{figure}

This retrospective study evaluated PET-only whole-brain parcellation, regional uptake quantification, cross-tracer generalization, and downstream clinical utility across local hospital cohorts and the multicenter Alzheimer's Disease Neuroimaging Initiative (ADNI) database (Figure~\ref{fig:overview}). The institutional review board of Wuhan Union Hospital (WHUH) approved the study (UHCT241190) and waived written informed consent for retrospective analysis of de-identified clinical data.

Local PET/MR examinations were acquired at WHUH through September 2025 on an integrated 3.0-T PET/MR system (SIGNA; GE Healthcare) across patients evaluated for cognitive impairment, parkinsonian syndromes, cerebrovascular disease, brain masses, and other neurological presentations (Table~\ref{tab:cohorts}; Figure~\ref{fig:overview}A). Seven radiotracers (\textsuperscript{18}F-FDG, \textsuperscript{11}C-CFT, \textsuperscript{18}F-FP-CIT, \textsuperscript{18}F-florbetapir, \textsuperscript{11}C-Pittsburgh compound B [\textsuperscript{11}C-PiB], \textsuperscript{18}F-florzolotau, and \textsuperscript{18}F-flortaucipir) were split into participant-disjoint training, validation, and internal test partitions, while \textsuperscript{11}C-methionine (\textsuperscript{11}C-MET) and \textsuperscript{18}F-DPA-714 were held out entirely as the WHUH unseen-tracer cohort.

External multicenter data were obtained from ADNI through August 2026 \cite{ref21,ref22}, encompassing eight radiotracers for anatomical benchmarking and dedicated ADNI cohorts for clinical staging, CSF biomarker concordance, FTD versus AD differentiation, cortical-factor modeling, and longitudinal analysis (Supplementary Methods~\ref{sec:s1} and Supplementary Table~\ref{tab:s1}).

\subsection{Anatomical Reference and Model Development}
Automated T1-weighted MRI segmentations generated with FastSurfer \cite{ref23} served as the anatomical pseudo-ground truth for model supervision and benchmarking. For training and benchmarking, paired MRI labels were rigidly aligned to native PET space, and reference labels underwent standardized visual quality control (QC) to exclude scans with cortical truncation or PET-to-MRI registration defects. Cohort-specific QC screening criteria and exclusion counts are detailed in Supplementary Methods~\ref{sec:s1} and Supplementary Table~\ref{tab:s1}.

DCCC Seg was trained from scratch on the QC-passed local training set using a three-dimensional full-resolution nnU-Net v2 architecture \cite{ref24} with horizontal flipping disabled to preserve hemispheric labels. For both training and MRI-free inference, each PET volume undergoes PET-only rigid alignment to the MNI152 template on a 1.5-mm isotropic grid via the DCCC rigid module, after which the network predicts 95 foreground anatomical structures, including 62 Desikan-Killiany-Tourville (DKT) cortical parcels \cite{ref25}, and restores labels to the native PET grid without MRI. DCCC Seg is openly distributed through DCCCSlicer (3D Slicer extension), DCCCcore (command-line interface), and dcccpy (Python package) \cite{ref26}. Full training, preprocessing, and deployment details appear in Supplementary Methods~\ref{sec:s2} and Supplementary Tables~\ref{tab:s2} and~\ref{tab:s14}.
\subsection{Comparative Benchmarking and Cross-Tracer Generalization}
We compared nine segmentation and atlas-propagation methods across the three QC-passed test cohorts (WHUH internal, combined ADNI test cohort, and unseen WHUH tracers):
\begin{enumerate}[leftmargin=1.8em, itemsep=2pt, topsep=4pt]
\item \textbf{\textit{MRI-assisted atlas propagation:}} SPM-MR \cite{ref27} and SynthMorph-MR \cite{ref28};
\item \textbf{\textit{PET-only atlas propagation:}} SynthMorph-PET \cite{ref28}, SNBPI \cite{ref15}, DCCC Morph \cite{ref14}, and a Landau-style PET-template baseline constructed from training-cohort tracer templates \cite{ref12};
\item \textbf{\textit{Direct PET segmentation:}} SynthSeg-PET (pretrained MRI SynthSeg 2.0 applied directly to PET without retraining) \cite{ref29,ref30}, FDG-NeuroSegmenter \cite{ref16}, and DCCC Seg.
\end{enumerate}

All nine methods were harmonized to 50 common anatomical regions (Common50) for head-to-head benchmarking. The Landau-style baseline used tracer-matched training templates when available and proxy templates for unseen tracers, whereas FDG-NeuroSegmenter used its publicly released fold-0 checkpoint and native preprocessing \cite{ref16}, including a dedicated external ADNI \textsuperscript{18}F-FDG comparison (Supplementary Methods~\ref{sec:s3}).

Primary quantitative performance was assessed using absolute relative regional standardized uptake value (SUV) error:

\begin{equation}
\text{SUV error (\%)} = \frac{\left|\text{SUV}_{\text{pred}} - \text{SUV}_{\text{ref}}\right|}{\text{SUV}_{\text{ref}}} \times 100\%,
\end{equation}

\noindent where SUV\textsubscript{pred} and SUV\textsubscript{ref} denote mean native-PET uptake within the predicted and MRI-reference regions before reference-region normalization. Anatomical fidelity was quantified using the macro Dice similarity coefficient (DSC) and symmetric 95th-percentile Hausdorff distance (HD95). Missing predicted regions received DSC = 0 when present in the reference; HD95 and uptake error were summarized over measurable regions. Comparator harmonization and sensitivity analyses are detailed in Supplementary Methods~\ref{sec:s3} and Supplementary Tables~\ref{tab:s3} and~\ref{tab:s4}.

To evaluate how multitracer exposure drives cross-tracer generalization, six cumulative-training experiments expanded training progressively from \textsuperscript{18}F-FDG alone through dopaminergic, amyloid, and tau tracers using a 34-class parcellation at 2-mm resolution on fixed test cohorts, keeping \textsuperscript{11}C-MET and \textsuperscript{18}F-DPA-714 excluded throughout (Figure~\ref{fig:cumulative}; Supplementary Methods~\ref{sec:s2}).
\subsection{Downstream Clinical and Biomarker Evaluation}
Downstream analyses compared DCCC Seg against PET-only deformable registration (DCCC Morph \cite{ref14}) across identical participants in four clinical domains (Supplementary Methods~\ref{sec:s4}). In ADNI, the earliest retained scan per participant and tracer was paired with the nearest clinical diagnosis or Elecsys CSF measurement within 180 days:
\begin{enumerate}[leftmargin=1.8em, itemsep=3pt, topsep=4pt]
\item \textbf{AD clinical-stage discrimination (ADNI):} Separation of cognitively unimpaired (CN) participants from those with mild cognitive impairment (MCI) or AD dementia was evaluated using \textsuperscript{18}F-FDG (temporoparietal, posterior cingulate, and precuneus composite), \textsuperscript{18}F-florbetapir (whole cortex), and \textsuperscript{18}F-flortaucipir (temporal meta-ROI including amygdala), each referenced to method-specific bilateral cerebellar gray matter. Pairwise stage contrasts (CN vs MCI, MCI vs AD, CN vs AD) appear in Supplementary Tables~\ref{tab:s5}--\ref{tab:s6}.
\item \textbf{CSF biomarker concordance (ADNI):} Spearman rank correlations were evaluated between \textsuperscript{18}F-florbetapir SUVr and uncensored CSF A$\beta$\textsubscript{42}, and between \textsuperscript{18}F-flortaucipir SUVr and CSF p-tau. Because native-space parcellations do not map one-to-one onto template-based voxelwise masks, target ROIs for DCCC Seg were derived outside ADNI on independent standardization cohorts for pipeline-level comparison: stepwise parcel selection on the GAAIN Centiloid \textsuperscript{11}C-PiB cohort \cite{ref10} supported whole cortex (62 DKT parcels) for \textsuperscript{18}F-florbetapir, and CN-versus-AD selection on the Mayo CenTauR cohort \cite{ref11} identified bilateral entorhinal cortex for \textsuperscript{18}F-flortaucipir, compared against DCCC Morph's standard temporal meta-ROI template, both referenced to bilateral cerebellar gray matter.
\item \textbf{Differential dementia diagnosis (ADNI):} Differentiation of FTD from AD dementia on \textsuperscript{18}F-FDG PET used a bilateral posterior (precuneus, posterior cingulate, inferior parietal) to frontotemporal (superior frontal, rostral anterior cingulate, entorhinal) metabolic ratio across same-acquisition-phase pairings.
\item \textbf{Clinical DAT report agreement (WHUH):} Agreement with routine nuclear medicine reports was evaluated for \textsuperscript{11}C-CFT and \textsuperscript{18}F-FP-CIT using bilateral and side-specific putaminal SUVr referenced to bilateral occipital gray matter (lower uptake indicating dopaminergic deficit). Primary endpoints were overall binary DAT status (AUC) and ordered hemispheric severity grading (negative through severe; Spearman $\rho$).
\end{enumerate}
\subsection{Factors Affecting Accuracy and Longitudinal Analyses}
Multivariable regression models in ADNI evaluated associations of MRI-derived cortical thickness and cortical SUVr with cortical DSC and absolute regional uptake error across \textsuperscript{18}F-FDG, amyloid, and tau cohorts, adjusting for age, sex, MRI-PET interval, intracranial volume, and tracer compound. In the WHUH internal test set, we assessed stability across visually negative versus positive scans and associations with apparent cerebellar white-matter signal-to-noise ratio (SNR; Supplementary Methods~\ref{sec:s5}).

In longitudinal ADNI pairs, we compared annualized SUVr change and the proportion of trajectories progressing in the expected biological direction (\textsuperscript{18}F-FDG decrease; amyloid or tau increase). To characterize PET-only morphometry, baseline and annualized bilateral hippocampal and lateral ventricular volumes from per-visit DCCC Seg and per-visit MRI FastSurfer were compared against official ADNI longitudinal FreeSurfer measurements \cite{ref31} (Supplementary Methods~\ref{sec:s6}).
\subsection{Statistical Analysis}
Benchmark metrics were averaged within participant and region, then across participants and regions equally, with participant-clustered bootstrap resampling (5,000 resamples) yielding 95\% confidence intervals (CIs). Paired AUC comparisons used DeLong tests \cite{ref32} in ADNI; other paired AUC, Cohen \textit{d}, and Spearman $\rho$ comparisons used participant-cluster bootstrap tests. Cortical factor models used participant-clustered covariance estimates, longitudinal SUVr comparisons used paired \textit{t} tests and exact McNemar tests, and volumetric agreement used absolute-agreement intraclass correlation, ICC(A,1) \cite{ref33}, and Pearson \textit{r}. All tests were two-sided, with raw \textit{P} values reported alongside family-specific Bonferroni thresholds in each table footnote.
\section{Results}
\subsection{Study Cohorts}
Across local WHUH and multicenter ADNI datasets, this study encompassed 13 PET radiotracers covering six biological pathways (Table~\ref{tab:cohorts}; Figure~\ref{fig:overview}A). Local development used 2,124 QC-passed training scans from 1,349 participants (659 women, 690 men) and 314 validation scans (194 participants, 101 women and 93 men) across seven tracers. Reference-QC anatomical benchmarking evaluated 629 WHUH internal test scans (384 participants, 182 women and 202 men), 88 WHUH unseen-tracer scans (38 \textsuperscript{11}C-MET and 50 \textsuperscript{18}F-DPA-714 from 88 participants, 46 women and 42 men), and 1,632 combined ADNI scans (1,115 participants; median age, 73 years [IQR, 68--78]; 519 women, 596 men).

\begin{table}[htbp]
\centering
\caption{Study cohorts and analytical populations.}
\label{tab:cohorts}
\footnotesize
\setlength{\tabcolsep}{4.5pt}
\begin{tabularx}{\textwidth}{@{}l *{5}{>{\centering\arraybackslash}X}@{}}
\toprule
\textbf{Characteristic} & \textbf{WHUH training} & \textbf{WHUH validation} & \textbf{WHUH test} & \textbf{WHUH unseen-tracer} & \textbf{ADNI test cohort} \\
\midrule
Participants, \textit{n} & 1,349 & 194 & 384 & 88 & 1,115 \\
PET scans, \textit{n} & 2,124 & 314 & 629 & 88 & 1,632 \\
\addlinespace[3pt]
\multicolumn{6}{@{}l}{\textbf{Age, years}} \\
\quad Median [IQR] & 62 [54, 69] & 61 [54, 69] & 63 [56, 70] & 56.5 [47.25, 67] & 73 [68, 78] \\
\quad Range & 8--87 & 16--84 & 21--86 & 13--81 & 55--94.6 \\
\addlinespace[3pt]
\multicolumn{6}{@{}l}{\textbf{Sex, \textit{n} (\%)}} \\
\quad Female & 659 (48.9) & 101 (52.1) & 182 (47.4) & 46 (52.3) & 519 (46.5) \\
\quad Male & 690 (51.1) & 93 (47.9) & 202 (52.6) & 42 (47.7) & 596 (53.5) \\
\addlinespace[3pt]
\multicolumn{6}{@{}l}{\textbf{Radiotracer, scans, \textit{n} (\%)}} \\
\quad \textsuperscript{18}F-FDG & 943 (44.4) & 136 (43.3) & 293 (46.6) & 0 (0.0) & 569 (34.9) \\
\quad \textsuperscript{11}C-CFT & 669 (31.5) & 97 (30.9) & 175 (27.8) & 0 (0.0) & 0 (0.0) \\
\quad \textsuperscript{18}F-FP-CIT & 106 (5.0) & 15 (4.8) & 32 (5.1) & 0 (0.0) & 0 (0.0) \\
\quad \textsuperscript{18}F-florbetapir & 286 (13.5) & 49 (15.6) & 97 (15.4) & 0 (0.0) & 524 (32.1) \\
\quad \textsuperscript{11}C-Pittsburgh compound B & 79 (3.7) & 14 (4.5) & 21 (3.3) & 0 (0.0) & 44 (2.7) \\
\quad \textsuperscript{18}F-florzolotau & 36 (1.7) & 2 (0.6) & 7 (1.1) & 0 (0.0) & 0 (0.0) \\
\quad \textsuperscript{18}F-flortaucipir & 5 (0.2) & 1 (0.3) & 4 (0.6) & 0 (0.0) & 206 (12.6) \\
\quad \textsuperscript{11}C-methionine & 0 (0.0) & 0 (0.0) & 0 (0.0) & 38 (43.2) & 0 (0.0) \\
\quad \textsuperscript{18}F-DPA-714 & 0 (0.0) & 0 (0.0) & 0 (0.0) & 50 (56.8) & 0 (0.0) \\
\quad \textsuperscript{18}F-florbetaben & 0 (0.0) & 0 (0.0) & 0 (0.0) & 0 (0.0) & 81 (5.0) \\
\quad \textsuperscript{18}F-NAV4694 & 0 (0.0) & 0 (0.0) & 0 (0.0) & 0 (0.0) & 60 (3.7) \\
\quad \textsuperscript{18}F-MK6240 & 0 (0.0) & 0 (0.0) & 0 (0.0) & 0 (0.0) & 101 (6.2) \\
\quad \textsuperscript{18}F-PI2620 & 0 (0.0) & 0 (0.0) & 0 (0.0) & 0 (0.0) & 47 (2.9) \\
\bottomrule
\end{tabularx}
\vspace{3pt}
\begin{minipage}{\textwidth}\scriptsize
Data are \textit{n} (\%) or median [IQR]. Sex percentages use participant counts; radiotracer percentages use scan counts. WHUH = Wuhan Union Hospital; ADNI = Alzheimer's Disease Neuroimaging Initiative; IQR = interquartile range.
\end{minipage}
\end{table}

\subsection{Regional Uptake Accuracy and Anatomical Agreement}
\begin{figure}[htbp]
\centering
\includegraphics[width=\textwidth,height=0.78\textheight,keepaspectratio]{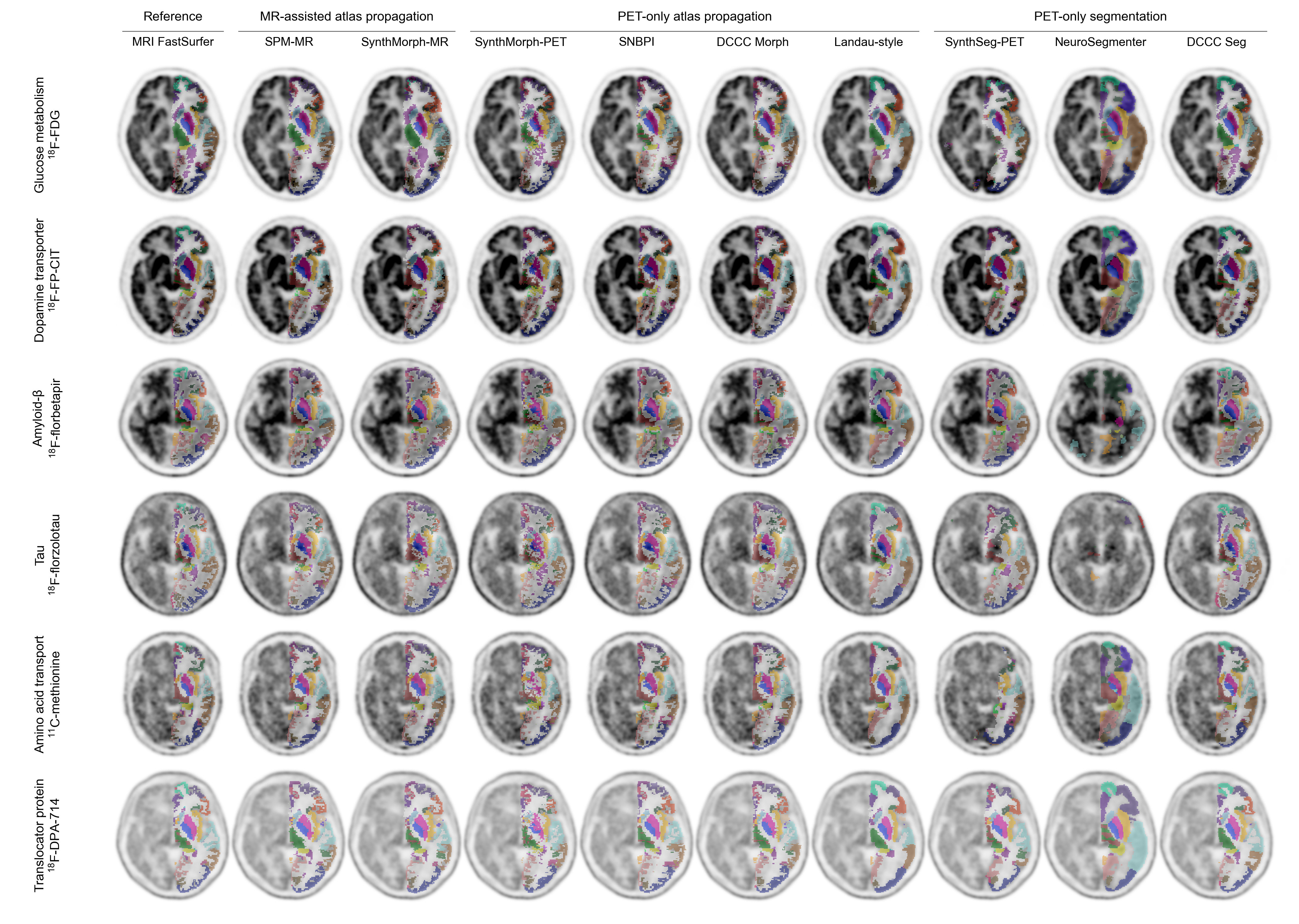}
\caption{\textbf{Qualitative comparison of brain parcellation methods across diverse PET radiotracers.} Representative native-space axial PET images compare MRI-derived FastSurfer reference parcellations with nine evaluated methods across \textsuperscript{18}F-FDG, \textsuperscript{18}F-FP-CIT, \textsuperscript{18}F-florbetapir, \textsuperscript{18}F-florzolotau, \textsuperscript{11}C-MET, and \textsuperscript{18}F-DPA-714. Columns show the MRI reference, SPM-MR, SynthMorph-MR, SynthMorph-PET, SNBPI, DCCC Morph, the Landau-style PET-template baseline, SynthSeg-PET, FDG-NeuroSegmenter, and DCCC Seg. SynthSeg-PET applies the pretrained MRI model to PET without retraining. Internal PET-template examples use tracer-matched templates, whereas unseen \textsuperscript{11}C-MET and \textsuperscript{18}F-DPA-714 examples use the best-performing training template (\textsuperscript{18}F-florzolotau) selected by lowest cohort uptake error.}
\label{fig:qualitative}
\end{figure}

Across all three reference-QC test cohorts, DCCC Seg achieved the lowest regional uptake error and tightest boundary distance among the nine evaluated methods (Figure~\ref{fig:qualitative}; Table~\ref{tab:benchmark}).

In WHUH internal testing (\textit{n} = 629), DCCC Seg reduced mean regional uptake error to 1.98\% (95\% CI, 1.93--2.04), roughly half that of the tracer-matched Landau-style PET template (3.81\%; 95\% CI, 3.65--3.96) and less than one-quarter that of DCCC Morph (8.05\%; 95\% CI, 7.85--8.26). DCCC Seg also achieved lower uptake error than MRI-assisted atlas propagation (SynthMorph-MR, 5.19\%; SPM-MR, 6.83\%). Correspondingly, DCCC Seg achieved the highest internal DSC (0.72; 95\% CI, 0.72--0.73) and lowest HD95 (2.37 mm; 95\% CI, 2.33--2.41), compared with 0.62 and 3.67 mm for the Landau-style baseline and 0.59 and 4.37 mm for SynthMorph-MR.

In the combined multicenter ADNI test cohort (\textit{n} = 1,632 across eight tracers), DCCC Seg maintained the lowest regional uptake error (3.97\%; 95\% CI, 3.89--4.05) and tightest boundary distance (HD95, 3.44 mm; 95\% CI, 3.39--3.50) of any method. Its external multicenter accuracy matched MRI-assisted atlas propagation (SynthMorph-MR, 4.39\%; HD95, 3.95 mm; SPM-MR, 6.47\%; HD95, 4.40 mm) and outperformed all PET-only comparators, including SynthMorph-PET (6.29\%), the Landau-style template (6.54\%), SNBPI (6.79\%, with evaluable results for 1,289 of 1,632 scans), and DCCC Morph (7.80\%). Although overall ADNI macro DSC for DCCC Seg (0.60; 95\% CI, 0.60--0.61) was slightly below MRI-assisted SynthMorph-MR (0.62; 95\% CI, 0.62--0.62), it exceeded all PET-only registration methods (0.42--0.52). Across individual ADNI tracers (Supplementary Table~\ref{tab:s3}; Supplementary Figures~\ref{fig:s1}--\ref{fig:s4}), DCCC Seg maintained uptake error below 5\% across both seen and unseen compounds---including 3.46\% on \textsuperscript{18}F-NAV4694, 4.33\%-4.38\% on \textsuperscript{18}F-florbetapir and \textsuperscript{18}F-florbetaben, and 3.28\% on \textsuperscript{18}F-flortaucipir---except \textsuperscript{11}C-PiB (5.24\%; DSC, 0.54). On the unseen second-generation tau tracers \textsuperscript{18}F-MK6240 (4.82\% error; DSC, 0.52) and \textsuperscript{18}F-PI2620 (4.13\% error; DSC, 0.52), DCCC Seg remained below 5\% error with the highest spatial overlap among PET-only methods, while MRI-assisted SynthMorph-MR achieved lower error.

On the dedicated external ADNI \textsuperscript{18}F-FDG subset (\textit{n} = 569), DCCC Seg achieved lower regional uptake error (3.60\% [95\% CI, 3.49--3.71] vs 4.05\% [95\% CI, 3.98--4.11]) and shorter boundary distance (HD95, 3.25 mm vs 3.67 mm) than the single-tracer FDG-NeuroSegmenter, with comparable spatial overlap (DSC, 0.61 vs 0.63; Supplementary Table~\ref{tab:s3}). Outside its \textsuperscript{18}F-FDG training domain, FDG-NeuroSegmenter uptake error rose to 31.14\% across the combined ADNI cohort and 52.27\% in the WHUH unseen-tracer cohort, while pretrained MRI SynthSeg-PET yielded low overlap without retraining (DSC, 0.21--0.36).

\begin{table}[htbp]
\centering
\caption{Regional uptake error and anatomical segmentation benchmark across reference-QC PET test cohorts (Common50 regions).}
\label{tab:benchmark}
\footnotesize
\setlength{\tabcolsep}{7pt}
\begin{tabularx}{\textwidth}{@{}Xccc@{}}
\toprule
\textbf{Cohort and Method} & \textbf{SUV Error, \% (95\% CI)} & \textbf{DSC (95\% CI)} & \textbf{HD95, mm (95\% CI)} \\
\midrule
\multicolumn{4}{@{}l}{\textbf{WHUH internal test}} \\
\midrule
\quad SPM-MR & 6.83 (6.31, 7.56) & 0.55 (0.55, 0.56) & 5.00 (4.24, 6.05) \\
\quad SynthMorph-MR & 5.19 (4.89, 5.61) & 0.59 (0.58, 0.59) & 4.37 (4.09, 4.79) \\
\quad DCCC Morph & 8.05 (7.85, 8.26) & 0.50 (0.50, 0.51) & 4.59 (4.56, 4.63) \\
\quad SynthMorph-PET & 5.86 (5.77, 5.95) & 0.47 (0.47, 0.47) & 4.83 (4.77, 4.91) \\
\quad SNBPI & 6.72 (6.52, 6.93) & 0.50 (0.49, 0.50) & 4.60 (4.55, 4.65) \\
\quad Landau-style PET template & 3.81 (3.65, 3.96) & 0.62 (0.61, 0.62) & 3.67 (3.63, 3.71) \\
\quad FDG-NeuroSegmenter\textsuperscript{a} & 11.97 (10.77, 13.14) & 0.46 (0.44, 0.48) & 18.21 (16.26, 20.13) \\
\quad FDG-NeuroSegmenter\textsuperscript{b} & 4.65 (4.58, 4.73) & 0.64 (0.63, 0.65) & 4.20 (3.73, 4.83) \\
\quad SynthSeg-PET & 7.29 (7.10, 7.48) & 0.36 (0.35, 0.39) & 19.08 (17.66, 20.45) \\
\quad DCCC Seg & \textbf{1.98 (1.93, 2.04)} & \textbf{0.72 (0.72, 0.73)} & \textbf{2.37 (2.33, 2.41)} \\
\addlinespace[4pt]
\multicolumn{4}{@{}l}{\textbf{ADNI test cohort}} \\
\midrule
\quad SPM-MR & 6.47 (6.31, 6.62) & 0.54 (0.54, 0.54) & 4.40 (4.36, 4.46) \\
\quad SynthMorph-MR & 4.39 (4.29, 4.48) & \textbf{0.62 (0.62, 0.62)} & 3.95 (3.93, 3.98) \\
\quad DCCC Morph & 7.80 (7.64, 7.94) & 0.47 (0.47, 0.48) & 5.06 (5.02, 5.09) \\
\quad SynthMorph-PET & 6.29 (6.18, 6.41) & 0.42 (0.42, 0.43) & 6.05 (5.86, 6.26) \\
\quad SNBPI\textsuperscript{c} & 6.79 (6.65, 6.93) & 0.49 (0.48, 0.49) & 4.86 (4.81, 4.90) \\
\quad Landau-style PET template\textsuperscript{d} & 6.54 (6.36, 6.70) & 0.52 (0.52, 0.52) & 4.82 (4.75, 4.87) \\
\quad FDG-NeuroSegmenter\textsuperscript{a} & 31.14 (29.53, 32.96) & 0.27 (0.25, 0.28) & 36.32 (34.85, 37.94) \\
\quad FDG-NeuroSegmenter\textsuperscript{b} & 4.05 (3.98, 4.11) & 0.63 (0.63, 0.64) & 3.67 (3.55, 3.84) \\
\quad SynthSeg-PET & 9.41 (9.02, 9.85) & 0.26 (0.25, 0.27) & 22.06 (21.16, 22.96) \\
\quad DCCC Seg & \textbf{3.97 (3.89, 4.05)} & 0.60 (0.60, 0.61) & \textbf{3.44 (3.39, 3.50)} \\
\addlinespace[4pt]
\multicolumn{4}{@{}l}{\textbf{WHUH unseen-tracer cohort}} \\
\midrule
\quad SPM-MR & 5.16 (4.69, 5.62) & 0.53 (0.52, 0.54) & 4.46 (4.34, 4.60) \\
\quad SynthMorph-MR & 3.88 (3.53, 4.23) & 0.56 (0.55, 0.57) & 4.32 (4.20, 4.46) \\
\quad DCCC Morph & 6.09 (5.63, 6.54) & 0.48 (0.47, 0.49) & 5.03 (4.88, 5.20) \\
\quad SynthMorph-PET & 4.80 (4.51, 5.06) & 0.44 (0.43, 0.45) & 5.42 (5.26, 5.61) \\
\quad SNBPI & 5.59 (5.15, 6.12) & 0.48 (0.47, 0.50) & 4.91 (4.74, 5.11) \\
\quad Landau-style PET template\textsuperscript{d} & 5.15 (4.67, 5.74) & 0.50 (0.47, 0.52) & 5.33 (4.98, 5.74) \\
\quad FDG-NeuroSegmenter\textsuperscript{a} & 52.27 (40.73, 66.48) & 0.34 (0.29, 0.39) & 44.80 (38.80, 51.31) \\
\quad SynthSeg-PET & 7.50 (6.97, 8.03) & 0.21 (0.18, 0.25) & 30.73 (27.91, 33.75) \\
\quad DCCC Seg & \textbf{3.04 (2.74, 3.36)} & \textbf{0.62 (0.61, 0.64)} & \textbf{3.35 (3.22, 3.52)} \\
\bottomrule
\end{tabularx}
\vspace{3pt}
\begin{minipage}{\textwidth}\scriptsize
Values are participant-equal regional macro means with 95\% CIs. SUV error is absolute relative error in regional mean native-PET uptake prior to reference-region normalization; DSC = Dice similarity coefficient; HD95 = symmetric pooled-surface 95th-percentile Hausdorff distance. Bold marks the best numerical performance among full-cohort rows within each cohort.\\[2pt]
\textsuperscript{a}~Non-\textsuperscript{18}F-FDG testing of FDG-NeuroSegmenter is outside its training domain and included for cross-tracer comparison.\\
\textsuperscript{b}~Results for \textsuperscript{18}F-FDG scans only.\\
\textsuperscript{c}~SNBPI returned evaluable results for 1,289 of 1,632 ADNI scans.\\
\textsuperscript{d}~Landau-style baseline uses tracer-matched training templates where available. For ADNI \textsuperscript{18}F-florbetaben (81 scans), the \textsuperscript{11}C-PiB template was selected from seven candidates by lowest cohort SUV error; WHUH unseen tracers (\textsuperscript{11}C-MET and \textsuperscript{18}F-DPA-714) likewise used oracle tracer-level template selection. For the additional ADNI tracers, fixed proxies were \textsuperscript{18}F-florbetapir for \textsuperscript{18}F-NAV4694 and \textsuperscript{18}F-flortaucipir for \textsuperscript{18}F-MK6240 and \textsuperscript{18}F-PI2620.
\end{minipage}
\end{table}

\subsection{Generalization to Unseen Tracers}
On tracers excluded from training (38 \textsuperscript{11}C-MET and 50 \textsuperscript{18}F-DPA-714 scans), DCCC Seg achieved the best quantitative and anatomical performance, with a regional uptake error of 3.04\% (95\% CI, 2.74--3.36), DSC of 0.62 (95\% CI, 0.61--0.64), and HD95 of 3.35 mm (95\% CI, 3.22--3.52; Table~\ref{tab:benchmark}). By comparison, MRI-assisted SynthMorph-MR yielded 3.88\% uptake error (DSC, 0.56), and the reference-selected Landau-style PET template yielded 5.15\% uptake error (DSC, 0.50).

\begin{figure}[htbp]
\centering
\includegraphics[width=\textwidth,height=0.72\textheight,keepaspectratio]{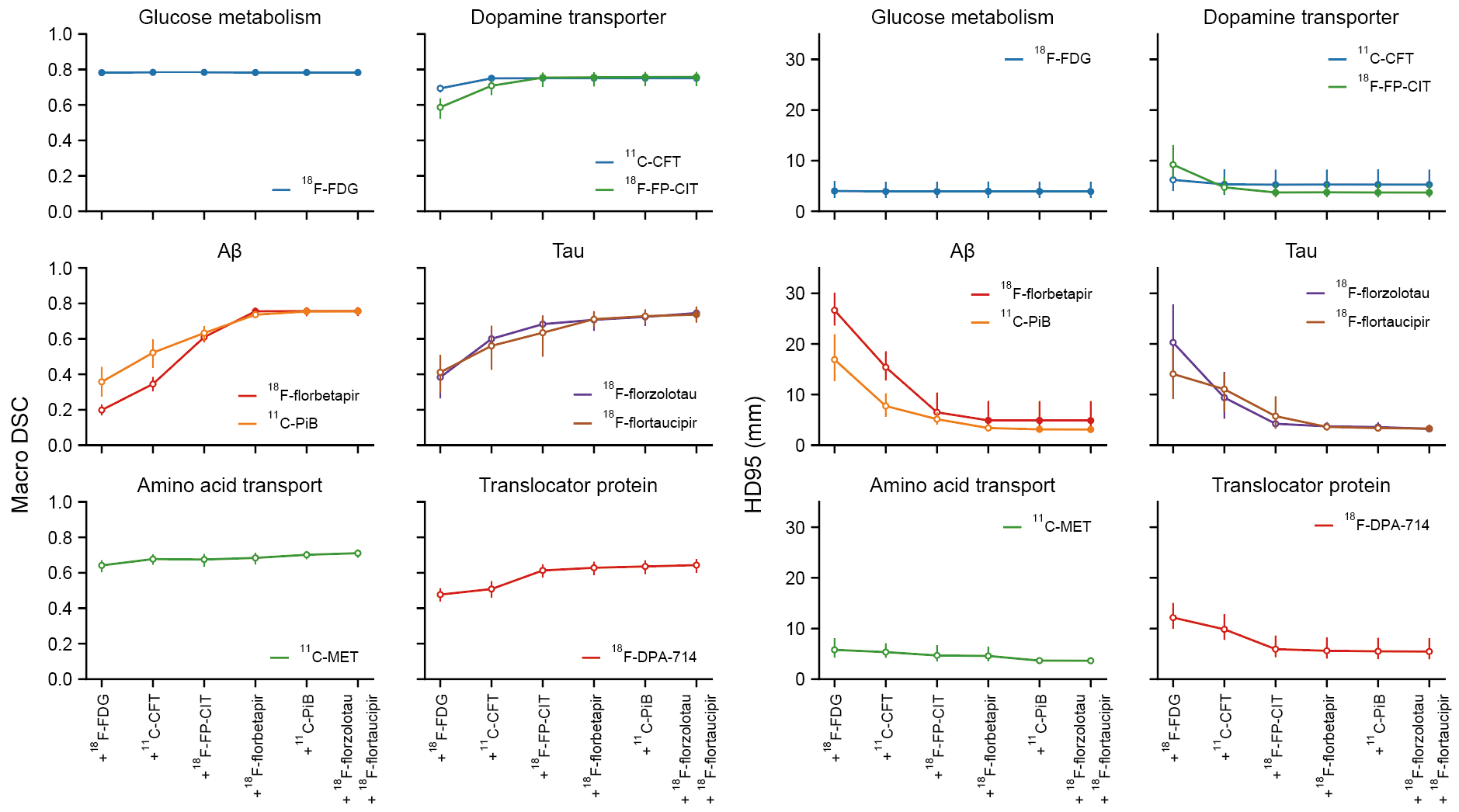}
\caption{\textbf{Cross-tracer generalization during cumulative multitracer training.} Macro Dice similarity coefficient (DSC; left) and symmetric 95th-percentile Hausdorff distance (HD95; right) across six cumulative-training stages expanding progressively from \textsuperscript{18}F-FDG through dopaminergic, amyloid-$\beta$, and tau tracers (34-class consolidated parcellation at 2-mm resolution). Points and error bars denote means and 95\% confidence intervals. Open and filled symbols represent tracers excluded from and included in training at each stage; \textsuperscript{11}C-MET and \textsuperscript{18}F-DPA-714 remained unseen throughout.}
\label{fig:cumulative}
\end{figure}

Cumulative-training experiments showed that expanding tracer diversity improved cross-tracer generalization without degrading accuracy on previously included targets (Figure~\ref{fig:cumulative}). Across all six stages, \textsuperscript{18}F-FDG DSC remained stable at approximately 0.78. Adding amyloid and dopaminergic tracers increased \textsuperscript{18}F-florbetapir DSC from 0.198 (\textsuperscript{18}F-FDG-only training) to 0.757 and \textsuperscript{18}F-FP-CIT DSC from 0.587 to 0.758. Performance on the permanently excluded tracers also improved steadily as training diversity grew: \textsuperscript{11}C-MET DSC increased from 0.642 to 0.711 (HD95 decreasing from 5.78 to 3.63 mm) and \textsuperscript{18}F-DPA-714 DSC increased from 0.477 to 0.643 (HD95 decreasing from 12.15 to 5.44 mm).

\subsection{Clinical Utility Across Tracers and Neurological Disorders}
Downstream comparisons between DCCC Seg and DCCC Morph covered four clinical tasks across Alzheimer's disease, frontotemporal dementia, and parkinsonism (Table~\ref{tab:clinical}).

\textbf{AD clinical discrimination (ADNI):} On \textsuperscript{18}F-FDG (\textit{n} = 1,422), DCCC Seg significantly improved discrimination of CN from MCI or AD dementia compared with DCCC Morph (AUC, 0.71 [95\% CI, 0.68--0.73] vs 0.68 [95\% CI, 0.65--0.71]; \textit{P} = .004) and increased effect-size separation (Cohen \textit{d}, $-$0.73 vs $-$0.64; \textit{P} = .004), both passing the six-test Bonferroni threshold ($\alpha$ = .0083). On \textsuperscript{18}F-florbetapir (\textit{n} = 1,293) and \textsuperscript{18}F-flortaucipir (\textit{n} = 900), primary CN-versus-impaired AUCs were comparable (0.70 vs 0.70, \textit{P} $>$~.99; 0.71 vs 0.71, \textit{P} = .64), while \textsuperscript{18}F-florbetapir effect size was numerically higher with DCCC Seg (Cohen \textit{d}, 0.77 vs 0.73; \textit{P} = .02). Secondary pairwise analyses showed that DCCC Seg significantly improved \textsuperscript{18}F-florbetapir separation for dementia-stage contrasts (CN vs AD: AUC 0.84 vs 0.82, \textit{P} $<$~.001; MCI vs AD: AUC 0.71 vs 0.69, \textit{P} $<$~.001), whereas CN-versus-MCI contrasts did not differ (Supplementary Tables~\ref{tab:s5}--\ref{tab:s6}).

\textbf{CSF biomarker concordance (ADNI):} Against Elecsys CSF assays, \textsuperscript{18}F-florbetapir SUVr derived from DCCC Seg correlated more strongly with CSF A$\beta$\textsubscript{42} than DCCC Morph (\textit{n} = 800; Spearman $\rho$, $-$0.62 [95\% CI, $-$0.66 to $-$0.58] vs $-$0.60 [95\% CI, $-$0.63 to $-$0.55]; unrounded oriented $\Delta$$\rho$ = +0.03 [95\% CI, +0.01 to +0.04]; \textit{P} = .004, passing $\alpha$ = .025). For \textsuperscript{18}F-flortaucipir versus CSF p-tau (\textit{n} = 499), correlations using the externally selected bilateral entorhinal ROI were comparable between methods ($\rho$, 0.48 [95\% CI, 0.40--0.55] vs 0.43 [95\% CI, 0.36--0.50]; unrounded $\Delta$$\rho$ = +0.04 [95\% CI, $-$0.01 to +0.10]; \textit{P} = .12).

\textbf{FTD versus AD differentiation (ADNI):} Across 571 same-phase pairs (7 FTD vs 261 AD participants), posterior-to-frontotemporal \textsuperscript{18}F-FDG AUCs did not differ significantly between DCCC Seg and DCCC Morph (0.69 [95\% CI, 0.62--0.76] vs 0.66 [95\% CI, 0.58--0.73]; $\Delta$AUC = +0.03 [95\% CI, $-$0.01 to +0.08]; \textit{P} = .14).

\textbf{Clinical DAT report agreement (WHUH):} Putaminal SUVr referenced to occipital gray matter achieved high agreement with clinical imaging reports for both dopaminergic tracers. For \textsuperscript{11}C-CFT (170 scans, 168 participants), overall binary DAT status AUC was 0.97 (95\% CI, 0.95--0.99) with DCCC Seg versus 0.97 (95\% CI, 0.94--0.99) with DCCC Morph (\textit{P} = .62), and hemispheric severity correlation across 337 hemispheres was $\rho$ = 0.75 (95\% CI, 0.68--0.80) versus 0.73 (95\% CI, 0.67--0.79; \textit{P} = .24). For \textsuperscript{18}F-FP-CIT (32 scans, 31 participants), overall AUC was 1.00 (95\% CI, 1.00--1.00) versus 1.00 (95\% CI, 0.97--1.00; \textit{P} = .82), with hemispheric severity correlation of $\rho$ = 0.80 (95\% CI, 0.65--0.89) versus 0.80 (95\% CI, 0.65--0.89; \textit{P} = .96; \textit{n} = 62 hemispheres; Supplementary Table~\ref{tab:s15}).

\textbf{Longitudinal SUVr tracking (ADNI):} In 540 longitudinal \textsuperscript{18}F-florbetapir pairs, DCCC Seg identified a significantly higher proportion of participants showing increasing SUVr than DCCC Morph (54.6\% [295/540] vs 50.6\% [273/540]; difference, +4.07 percentage points [95\% CI, 1.30--6.85]; \textit{P} = .008, passing $\alpha$ = .0083; Supplementary Table~\ref{tab:s7}). Mean annualized SUVr changes and expected-direction proportions for \textsuperscript{18}F-FDG (\textit{n} = 578) and \textsuperscript{18}F-flortaucipir (\textit{n} = 207) did not differ significantly after correction.

\begin{table}[htbp]
\centering
\caption{Downstream clinical and biomarker performance of DCCC Seg versus DCCC Morph across radiotracers and neurological disorders.}
\label{tab:clinical}
\footnotesize
\setlength{\tabcolsep}{5.5pt}
\begin{tabularx}{\textwidth}{@{}Xlccc@{}}
\toprule
\textbf{Clinical Task and Radiotracer} & \textbf{Metric} & \textbf{DCCC Morph (95\% CI)} & \textbf{DCCC Seg (95\% CI)} & \textbf{Raw \textit{P}} \\
\midrule
\multicolumn{5}{@{}l}{\textbf{AD clinical diagnosis (ADNI: CN vs MCI+AD)\textsuperscript{a}}} \\
\quad \textsuperscript{18}F-FDG & AUC & 0.68 (0.65, 0.71) & 0.71 (0.68, 0.73) & \textbf{.004} \\
\quad \textsuperscript{18}F-FDG & Cohen \textit{d} & $-$0.64 ($-$0.75, $-$0.54) & $-$0.73 ($-$0.84, $-$0.63) & \textbf{.004} \\
\quad \textsuperscript{18}F-florbetapir & AUC & 0.70 (0.67, 0.73) & 0.70 (0.67, 0.73) & $>$~.99 \\
\quad \textsuperscript{18}F-florbetapir & Cohen \textit{d} & 0.73 (0.62, 0.84) & 0.77 (0.66, 0.88) & .02 \\
\quad \textsuperscript{18}F-flortaucipir & AUC & 0.71 (0.67, 0.74) & 0.71 (0.67, 0.75) & .64 \\
\quad \textsuperscript{18}F-flortaucipir & Cohen \textit{d} & 0.86 (0.74, 0.99) & 0.87 (0.75, 0.99) & .70 \\
\addlinespace[4pt]
\multicolumn{5}{@{}l}{\textbf{CSF biomarker concordance (ADNI)\textsuperscript{b}}} \\
\quad \textsuperscript{18}F-florbetapir vs CSF A$\beta$\textsubscript{42} & Spearman $\rho$ & $-$0.60 ($-$0.63, $-$0.55) & $-$0.62 ($-$0.66, $-$0.58) & \textbf{.004} \\
\quad \textsuperscript{18}F-flortaucipir vs CSF p-tau & Spearman $\rho$ & 0.43 (0.36, 0.50) & 0.48 (0.40, 0.55) & .12 \\
\addlinespace[4pt]
\multicolumn{5}{@{}l}{\textbf{Differential dementia diagnosis (ADNI: FTD vs AD, exploratory)}} \\
\quad \textsuperscript{18}F-FDG & AUC & 0.66 (0.58, 0.73) & 0.69 (0.62, 0.76) & .14 \\
\addlinespace[4pt]
\multicolumn{5}{@{}l}{\textbf{Clinical DAT report agreement (WHUH)\textsuperscript{c}}} \\
\quad \textsuperscript{11}C-CFT & Overall status AUC & 0.97 (0.94, 0.99) & 0.97 (0.95, 0.99) & .62 \\
\quad \textsuperscript{11}C-CFT & Severity Spearman $\rho$ & 0.73 (0.67, 0.79) & 0.75 (0.68, 0.80) & .24 \\
\quad \textsuperscript{18}F-FP-CIT & Overall status AUC & 1.00 (0.97, 1.00) & 1.00 (1.00, 1.00) & .82 \\
\quad \textsuperscript{18}F-FP-CIT & Severity Spearman $\rho$ & 0.80 (0.65, 0.89) & 0.80 (0.65, 0.89) & .96 \\
\bottomrule
\end{tabularx}
\vspace{3pt}
\begin{minipage}{\textwidth}\scriptsize
Bold \textit{P} values meet the Bonferroni thresholds below. AD = Alzheimer's disease; ADNI = Alzheimer's Disease Neuroimaging Initiative; AUC = area under the receiver operating characteristic curve; CI = confidence interval; CN = cognitively unimpaired; CSF = cerebrospinal fluid; DAT = dopamine transporter; FTD = frontotemporal dementia; MCI = mild cognitive impairment; WHUH = Wuhan Union Hospital.\\[2pt]
\textsuperscript{a}~Bonferroni $\alpha = .0083$ for six ADNI diagnostic comparisons. Signed Cohen \textit{d} is impaired minus CN. Pairwise stage contrasts appear in Supplementary Tables~\ref{tab:s5}--\ref{tab:s6}.\\
\textsuperscript{b}~Bonferroni $\alpha = .025$ for the two CSF concordance comparisons.\\
\textsuperscript{c}~Bonferroni $\alpha = .0125$ for four displayed DAT comparisons. Additional DAT endpoints appear in Supplementary Table~\ref{tab:s15}.
\end{minipage}
\end{table}

\subsection{Uptake Patterns, Apparent SNR, Atrophy, and Volumetry}
\begin{figure}[htbp]
\centering
\includegraphics[width=0.94\textwidth,height=0.76\textheight,keepaspectratio]{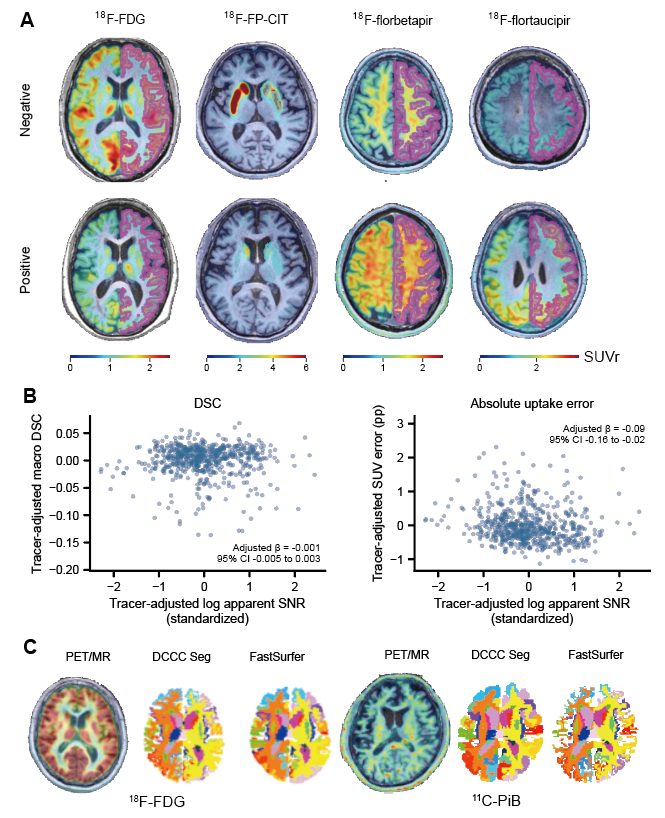}
\caption{\textbf{Segmentation and quantification across uptake patterns, apparent SNR, and cortical atrophy.} \textbf{(A)}~Representative DCCC Seg cortical and subcortical contours overlaid on visually negative and positive examinations across \textsuperscript{18}F-FDG, \textsuperscript{18}F-FP-CIT, \textsuperscript{18}F-florbetapir, and \textsuperscript{18}F-flortaucipir, illustrating anatomical stability across divergent physiological and pathological uptake patterns. \textbf{(B)}~Tracer-adjusted associations of apparent signal-to-noise ratio (SNR) with macro DSC (left) and absolute regional uptake error (right). Each point represents one participant-tracer observation. \textbf{(C)}~Illustrative severe cortical atrophy cases on \textsuperscript{18}F-FDG (left) and \textsuperscript{11}C-PiB (right) showing PET/MR overlays, DCCC Seg predictions, and quality-controlled FastSurfer MRI references. Finite PET resolution smoothed narrowed sulci into more confluent cortical labels, producing cortical gray-matter volume overestimation relative to FastSurfer in both the \textsuperscript{18}F-FDG case (520 vs 409 mL, +27\%; cortical DSC, 0.49; regional uptake error, 4.34\%) and the \textsuperscript{11}C-PiB case (567 vs 387 mL, +46\%; cortical DSC, 0.52; regional uptake error, 3.57\%).}
\label{fig:robustness}
\end{figure}

DCCC Seg maintained low regional uptake error across visually negative and positive pathological uptake patterns (Figure~\ref{fig:robustness}A; Supplementary Table~\ref{tab:s11}). Across the five tracers included in the comparisons, state-specific DSC ranged from 0.67 to 0.75 and uptake error from 1.75\% to 2.34\%. Only \textsuperscript{18}F-florbetapir DSC differed after Bonferroni correction (negative, 0.720 vs positive, 0.696; difference, $-$0.024 [95\% CI, $-$0.037 to $-$0.009]; \textit{P} $<$~.001; $\alpha$ = .005 for 10 comparisons), whereas regional uptake error did not differ between states for any tracer (all \textit{P} $\ge$ .02). Higher apparent SNR was associated with lower regional uptake error ($\beta$ = $-$0.09 percentage points per SD of log SNR, 95\% CI, $-$0.16 to $-$0.02, \textit{P} = .009). The estimated change in DSC was close to zero ($\beta$ = $-$0.001, 95\% CI, $-$0.005 to 0.003, \textit{P} = .68, Figure~\ref{fig:robustness}B and Supplementary Table~\ref{tab:s8}).

In multivariable ADNI factor models (Supplementary Table~\ref{tab:s12}), cortical thinning strongly reduced cortical DSC across all three tracer families. Per 0.10-mm thinning, $\beta$ was $-$0.012 (95\% CI, $-$0.015 to $-$0.009) for \textsuperscript{18}F-FDG, $-$0.016 (95\% CI, $-$0.018 to $-$0.014) for amyloid, and $-$0.017 (95\% CI, $-$0.021 to $-$0.013) for tau (all \textit{P} $<$~.001). By contrast, associations between cortical thinning and absolute regional uptake error did not pass the Bonferroni threshold for six comparisons per tracer family ($\alpha$ = .0083), showing no association for \textsuperscript{18}F-FDG (\textit{P} = .32) and nominal positive associations for amyloid (+0.17 percentage points per 0.10 mm; \textit{P} = .010) and tau (+0.38 percentage points; \textit{P} = .02). The thickness-by-SUVr interaction was significant for amyloid cortical DSC (\textit{P} = .006). Illustrative cases with marked cortical atrophy (Figure~\ref{fig:robustness}C) showed how finite PET spatial resolution blends narrowed sulci into more confluent cortical masks. In a representative atrophic \textsuperscript{18}F-FDG scan, DCCC Seg overestimated cortical gray-matter volume by +27\% relative to FastSurfer (520 vs 409 mL; cortical DSC, 0.49) while keeping regional uptake error at 4.34\%. A similarly atrophic \textsuperscript{11}C-PiB scan showed +46\% cortical volume overestimation (567 vs 387 mL; cortical DSC, 0.52) with a regional uptake error of 3.57\%.

Volumetric comparison against official ADNI longitudinal FreeSurfer measurements defined the structural measurement scope of PET-only parcellation (Supplementary Figure~\ref{fig:s5}; Supplementary Tables~\ref{tab:s9}, \ref{tab:s10}, and~\ref{tab:s13}). At baseline, DCCC Seg closely matched MRI for large, high-contrast lateral ventricles (ICC = 0.97; 95\% CI, 0.96--0.98) and showed moderate agreement for small hippocampi (ICC = 0.43; 95\% CI, 0.38--0.47). For annualized volume change, agreement remained substantial for lateral ventricles (ICC = 0.71; \textit{r} = 0.74) but fell near zero for hippocampi (ICC = 0.04; \textit{r} = 0.05). Independently processed per-visit MRI FastSurfer also showed low longitudinal hippocampal agreement against the within-subject longitudinal FreeSurfer reference (ICC = 0.29, compared with 0.96 for ventricles), indicating that both finite PET resolution and the absence of temporal consistency constrain small-structure change tracking.

\section{Discussion}
A single native-space PET segmentation network can deliver individualized whole-brain parcellation and regional quantification across 13 radiotracers and multicenter scanners without structural MRI. Across cohorts, DCCC Seg achieved the highest quantitative and anatomical accuracy in internal and unseen-tracer testing, outperformed all PET-only template and deformable registration comparators, and matched MRI-assisted atlas propagation (SynthMorph-MR and SPM-MR) in external multicenter ADNI evaluation. Achieving multicenter quantification comparable to MRI-assisted atlas propagation demonstrates strong cross-site generalizability from direct PET parcellation. Although MRI-assisted registration retained a slight advantage in voxel-level overlap (DSC) on ADNI, direct native-space parcellation preserved regional uptake fidelity well for semi-quantitative biomarker measurement.

Joint multitracer training explains why this unified model generalizes well beyond single-tracer solutions \cite{ref12,ref13,ref16,ref17} and population-template pipelines \cite{ref14,ref15}. On external ADNI \textsuperscript{18}F-FDG, DCCC Seg achieved lower uptake error and tighter boundary alignment than the dedicated single-tracer FDG-NeuroSegmenter while maintaining robust accuracy on molecular pathways never encountered during training (\textsuperscript{11}C-MET, \textsuperscript{18}F-DPA-714, and unseen ADNI amyloid compounds). As shown by the cumulative-training experiments, exposing one network to markedly different physiological and pathological uptake landscapes forces it to anchor segmentation on tracer-invariant cerebral geometry rather than tracer-specific intensity contrasts. This training strategy improved out-of-domain generalization without degrading \textsuperscript{18}F-FDG performance, while preserving uptake accuracy across negative and positive scans and stable spatial overlap across varying image SNR. In this sense, multitracer supervision separates cerebral anatomy from tracer-specific and pathological intensity variation, complementing adversarial decomposition methods designed to isolate disease-specific PET abnormalities from physiological uptake \cite{ref34}. Even on the unseen second-generation tau tracers \textsuperscript{18}F-MK6240 and \textsuperscript{18}F-PI2620, where prominent off-target meningeal and skull uptake complicates outer cortical boundary delineation and tau scans accounted for fewer than 2\% of the local training set, DCCC Seg kept regional uptake error below 5\% (4.13\%-4.82\%) and achieved the highest spatial overlap among PET-only approaches, though MRI-assisted registration still held an edge. Expanding tau PET training coverage is therefore a practical next step to narrow this remaining gap with MRI-assisted methods.

Our findings also underscore a methodological distinction with practical implications for PET quality control: geometric overlap (DSC) and quantitative uptake fidelity respond differently to cortical anatomy and image quality. Because DSC weights every boundary voxel equally regardless of intensity gradient, subtle shifts across smooth sulcal or parenchymal interfaces penalize DSC without materially altering regional mean SUV. Consistent with observations in \textsuperscript{18}F-FDG PET \cite{ref16}, cortical thinning significantly lowered cortical DSC across \textsuperscript{18}F-FDG, amyloid, and tau cohorts, whereas its associations with regional uptake error were smaller and did not survive Bonferroni correction. Even in markedly atrophic brains where partial-volume blurring \cite{ref35} bridges narrow sulci and inflates apparent cortical volume, regional uptake error remained low (4.34\% and 3.57\% in our illustrative \textsuperscript{18}F-FDG and \textsuperscript{11}C-PiB cases), and higher apparent SNR was modestly associated with lower uptake error (\textit{P} = .009) while DSC remained unchanged (\textit{P} = .68). From a clinical perspective, this anatomical uncertainty also carries limited practical penalty in advanced neurodegenerative disease: in amyloid PET, higher cortical uptake partially offset cortical-thinning effects on segmentation agreement and reduced relative uptake error (Supplementary Table~\ref{tab:s12}), and across tracers, pronounced pathological signal changes in atrophic dementia stages greatly exceed modest boundary-related uptake variation. Benchmarking MRI-free PET parcellation tools should therefore prioritize regional uptake accuracy and biological endpoint validity alongside conventional overlap metrics.

Improved anatomical sampling translated directly into stronger performance on clinically and biologically rigorous endpoints. Compared with PET-only deformable registration (DCCC Morph), DCCC Seg significantly improved ADNI \textsuperscript{18}F-FDG discrimination between cognitively unimpaired and impaired individuals and strengthened \textsuperscript{18}F-florbetapir concordance with CSF A$\beta$\textsubscript{42} across 800 participants using an independently validated GAAIN Centiloid cortex \cite{ref10}. While overall CN-versus-impaired discrimination was comparable between methods for \textsuperscript{18}F-florbetapir and \textsuperscript{18}F-flortaucipir, native-space parcellation yielded consistent gains on \textsuperscript{18}F-florbetapir in dementia-stage contrasts where cortical atrophy is pronounced (CN vs AD and MCI vs AD). DCCC Seg also matched clinical nuclear medicine reads on parkinsonian DAT imaging (AUC, 0.97--1.00) and tracked longitudinal \textsuperscript{18}F-florbetapir trajectories more consistently in the expected biological direction. Taken together, these findings show that a single MRI-free framework can support standardized quantitative PET across neurodegenerative disease trials, retrospective multicenter archives, and routine PET/CT workflows when paired MRI is unavailable.

Evaluating morphometry and severe atrophy clarifies the intended scope of PET-only parcellation. DCCC Seg recovered baseline ventricular volume with near-MRI fidelity (ICC = 0.97) and tracked annualized ventricular expansion moderately well (ICC = 0.71), confirming that large, high-contrast CSF spaces are accessible from PET alone. In contrast, annualized hippocampal volume change showed near-zero agreement (ICC = 0.04), and independent per-visit MRI FastSurfer itself dropped to ICC = 0.29 against ADNI's within-subject longitudinal FreeSurfer pipeline \cite{ref31}. Thus, small-structure longitudinal morphometry requires both MRI-level spatial resolution and temporally regularized longitudinal architectures, whereas PET-only parcellation is purpose-built for regional uptake quantification and coarse structural assessment rather than fine cortical or hippocampal volumetry. To support transparent clinical verification and scalable research use, DCCC Seg is openly distributed through DCCCSlicer for interactive visual review alongside DCCCcore and dcccpy for reproducible batch pipelines \cite{ref26}.

Several study boundaries merit consideration. The FTD (\textit{n} = 7) and local tau PET subgroups were modest in size, and short-interval test-retest scans were not available to define minimum detectable longitudinal change thresholds \cite{ref19}. Prospective evaluation in routine clinical reporting will further establish how MRI-free regional quantification informs clinical interpretation near quantitative positivity cutoffs.

In conclusion, DCCC Seg establishes an accurate, open-source standard for multitracer PET-only brain parcellation and regional quantification. By outperforming existing PET-only approaches, matching MRI-assisted atlas propagation in external multicenter testing, and strengthening key diagnostic and CSF biomarker endpoints, DCCC Seg removes a major operational barrier to standardized quantitative brain PET whenever structural MRI is unavailable.
\section*{Consent Statement}
The retrospective analysis of local Wuhan Union Hospital (WHUH) PET/MR data was approved by the institutional review board of WHUH (UHCT241190), which waived written informed consent for de-identified clinical records. For the Alzheimer's Disease Neuroimaging Initiative (ADNI) cohorts, all procedures were approved by the institutional review boards of the participating sites, and written informed consent was obtained from all participants or their legally authorized representatives.
\section*{Conflicts of Interest}
Dong Zhang and Junyi Wang are employees of Ant Group. All other authors declare no conflicts of interest related to this work.
\section*{Funding Sources}
This work was supported by the National Natural Science Foundation of China (Grant No. 82372081).
\section*{Data and Code Availability}
ADNI data are publicly available to qualified researchers upon application at \url{https://adni.loni.usc.edu}. Local clinical PET/MR data are not publicly available owing to patient privacy regulations but may be requested from the corresponding authors subject to institutional approval. DCCC Seg model weights and code are openly available through DCCCSlicer, DCCCcore, and dcccpy (\url{https://github.com/tctco/DCCCSlicer}).
\section*{Acknowledgments}
We thank Long Xie, PhD, for valuable suggestions on methodological comparisons. We thank the participants and investigators of the Alzheimer's Disease Neuroimaging Initiative (ADNI) for collecting and sharing the data used in this study. ADNI data collection and sharing are funded by the National Institute on Aging (National Institutes of Health grant U19 AG024904). The grantee organization is the Northern California Institute for Research and Education. ADNI has previously received support from the National Institute of Biomedical Imaging and Bioengineering, the Canadian Institutes of Health Research, and private-sector contributors through the Foundation for the National Institutes of Health: AbbVie; Alzheimer's Association; Alzheimer's Drug Discovery Foundation; Araclon Biotech; BioClinica, Inc.; Biogen; Bristol-Myers Squibb Company; CereSpir, Inc.; Cogstate; Eisai Inc.; Elan Pharmaceuticals, Inc.; Eli Lilly and Company; EuroImmun; F. Hoffmann-La Roche Ltd and its affiliated company Genentech, Inc.; Fujirebio; GE Healthcare; IXICO Ltd.; Janssen Alzheimer Immunotherapy Research \& Development, LLC; Johnson \& Johnson Pharmaceutical Research \& Development LLC; Lumosity; Lundbeck; Merck \& Co., Inc.; Meso Scale Diagnostics, LLC; NeuroRx Research; Neurotrack Technologies; Novartis Pharmaceuticals Corporation; Pfizer Inc.; Piramal Imaging; Servier; Takeda Pharmaceutical Company; and Transition Therapeutics.
\section*{Declaration of Generative AI Use}
The authors used generative AI tools to assist with code development and language editing. All AI-assisted code and text were reviewed, verified, and edited by the authors, who take full responsibility for the accuracy and integrity of the work.

\clearpage
\setcounter{section}{0}
\setcounter{subsection}{0}
\setcounter{table}{0}
\setcounter{figure}{0}
\renewcommand{\thesection}{S\arabic{section}}
\renewcommand{\thesubsection}{S\arabic{section}.\arabic{subsection}}
\renewcommand{\thetable}{S\arabic{table}}
\renewcommand{\thefigure}{S\arabic{figure}}
\renewcommand{\theHsection}{S\arabic{section}}
\renewcommand{\theHsubsection}{S\arabic{section}.\arabic{subsection}}
\renewcommand{\theHtable}{S\arabic{table}}
\renewcommand{\theHfigure}{S\arabic{figure}}
\titleformat{\section}{\large\bfseries\color{accent}}{Supplementary Methods~\thesection:}{0.5em}{}

\begin{center}
{\LARGE\bfseries\color{accent} Supplementary Material\par}
\vspace{5pt}
{\large\bfseries A unified model for multitracer PET-only brain parcellation and quantification\par}
\vspace{4pt}
{\small\color{muted} Cheng Tang, Hanyi Fang, et al.\par}
\end{center}
\vspace{4pt}
\noindent{\color{accent!40}\rule{\textwidth}{0.8pt}}

\section*{Contents}
\begin{figure}[p]
\centering
\includegraphics[width=0.95\textwidth,height=0.78\textheight,keepaspectratio]{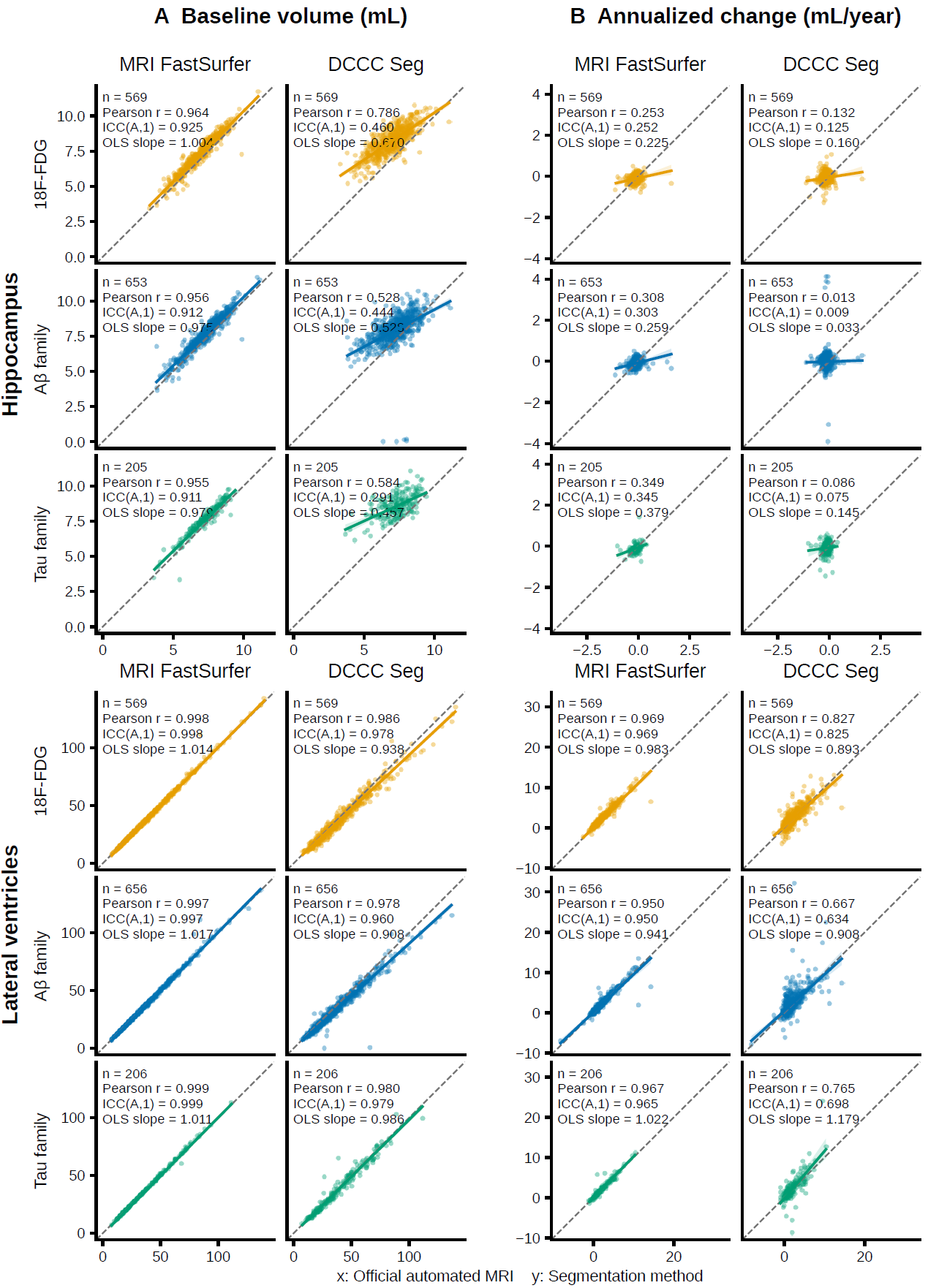}
\caption{\textbf{Exploratory evaluation of cross-sectional and longitudinal brain volumetry using PET-only segmentation.} \textbf{(A)}~Agreement in baseline hippocampal and lateral ventricular volumes. \textbf{(B)}~Agreement in annualized volume changes. Measurements derived from MRI-based FastSurfer and PET-only DCCC Seg were compared against official ADNI FreeSurfer measurements across \textsuperscript{18}F-FDG, amyloid-$\beta$, and tau PET cohorts. The ADNI reference used longitudinal FreeSurfer processing, whereas FastSurfer and DCCC Seg were applied independently at each visit. Solid lines represent ordinary least-squares regression fits, and dashed lines indicate the line of identity. Shading indicates 95\% confidence intervals. Pearson's correlation coefficient (\textit{r}), intraclass correlation coefficient [ICC(A,1)], regression slope, and sample size are reported.}
\label{fig:s5}
\end{figure}

\begin{itemize}[leftmargin=1.5em, itemsep=1pt, topsep=3pt, parsep=0pt]
\small
\item \hyperref[sec:s1]{Supplementary Methods S1--S6 and Statistical Reporting}
\item \hyperref[sec:sres1]{Supplementary Results S1: Anatomical and Reference Limitations}
\item \textbf{Table~\ref{tab:s1}:} Analytical Populations
\item \textbf{Table~\ref{tab:s2}:} Final and Cumulative Model Configurations
\item \textbf{Table~\ref{tab:s3}:} Common50 Benchmark by Cohort and Tracer
\item \textbf{Table~\ref{tab:s4}:} FDG-NeuroSegmenter Erosion Sensitivity
\item \textbf{Table~\ref{tab:s5}:} ADNI Pairwise Clinical-stage AUC
\item \textbf{Table~\ref{tab:s6}:} ADNI Pairwise Clinical-stage Cohen \textit{d}
\item \textbf{Table~\ref{tab:s7}:} Longitudinal SUVr Change and Expected Direction
\item \textbf{Table~\ref{tab:s8}:} Apparent Signal to Noise and DCCC Seg Performance
\item \textbf{Table~\ref{tab:s9}:} Hippocampal Volume Agreement by Tracer Family
\item \textbf{Table~\ref{tab:s10}:} Lateral Ventricular Volume Agreement by Tracer Family
\item \textbf{Table~\ref{tab:s11}:} Segmentation and Uptake Error by Imaging State
\item \textbf{Table~\ref{tab:s12}:} Factors Associated with Cortical Segmentation Agreement and Uptake Error
\item \textbf{Table~\ref{tab:s13}:} Baseline and Longitudinal Volume Agreement with Official MRI in ADNI
\item \textbf{Table~\ref{tab:s14}:} Effect of FP16 Weight Storage
\item \textbf{Table~\ref{tab:s15}:} DAT Clinical Report Agreement
\item \textbf{Figure~\ref{fig:s1}:} Regional Segmentation Error in WHUH
\item \textbf{Figure~\ref{fig:s2}:} Regional Uptake Error in WHUH
\item \textbf{Figure~\ref{fig:s3}:} Regional Segmentation Error for Additional ADNI Tracers
\item \textbf{Figure~\ref{fig:s4}:} Regional Uptake Error for Additional ADNI Tracers
\item \textbf{Figure~\ref{fig:s5}:} Exploratory Longitudinal Brain Volumetry
\end{itemize}

\section{Study Cohorts and Analytical Populations}\label{sec:s1}
Local PET examinations were acquired at WHUH through September 2025. Reference visual quality control (QC) screened central axial slices of the harmonized 50-region cortical parcellation for cortical truncation or PET-to-MRI registration defects, excluding 24 of 2,148 training scans (1,358 participants), 4 of 633 internal-test scans (386 participants) for insufficient FastSurfer cortical support, and 2 of 90 unseen-tracer scans (90 participants; both \textsuperscript{11}C-MET) for insufficient cortical reference support. All 314 validation scans (194 participants) were retained to preserve the fixed validation split. After QC, local development used 2,124 training scans from 1,349 participants (659 women, 690 men) and 314 validation scans. The WHUH internal benchmark included 629 scans from 384 participants (182 women, 202 men). The WHUH unseen-tracer benchmark included 88 scans from 88 participants (46 women, 42 men), comprising 38 \textsuperscript{11}C-MET and 50 \textsuperscript{18}F-DPA-714 scans.

For external multicenter anatomical benchmarking in ADNI (paired structural MRI acquired within 180 days of PET across all benchmarking cohorts), 28 of 1,452 longitudinal baseline PET/MRI scans (976 participants) were excluded before benchmarking (1 unavailable fixed PET file, 19 missing or unverified local MRI references, 1 failed native-MRI label prescreen, and 7 failed PET-space reference QC), yielding 1,424 QC-passed baseline scans from 961 participants (median age at earliest retained scan, 73 years [IQR, 69--78]; 440 women, 521 men): 569 \textsuperscript{18}F-FDG, 524 \textsuperscript{18}F-florbetapir, 206 \textsuperscript{18}F-flortaucipir, 81 \textsuperscript{18}F-florbetaben, and 44 \textsuperscript{11}C-PiB. The combined ADNI benchmark comprised these 1,424 baseline scans and 208 scans from 159 participants across three additional tracers (60 \textsuperscript{18}F-NAV4694, 101 \textsuperscript{18}F-MK6240, and 47 \textsuperscript{18}F-PI2620). The samples shared five participants and no scans, yielding 1,632 scans from 1,115 unique participants.

For baseline clinical discrimination, the earliest retained PET scan per participant and tracer family was selected. Diagnoses were linked to the nearest valid official clinical assessment within 180 days. Cognitively unimpaired status was assigned from clinical assessment. Alzheimer's disease dementia required recorded Alzheimer etiology; other or unresolved etiologies and unavailable diagnoses retained their exclusion status.
\subsection*{WHUH PET/MR Acquisition}
WHUH PET/MR examinations were acquired in three-dimensional mode on an integrated 3.0-T PET/MR scanner (SIGNA; GE Healthcare). Typical clinical acquisition protocols were as follows: \textsuperscript{18}F-FDG (typical injected activity, 204 MBq [5.5 mCi]), acquired 45--65 minutes after injection (20-minute emission); \textsuperscript{11}C-CFT (252 MBq [6.8 mCi]), 50--70 minutes after injection (20-minute emission); \textsuperscript{18}F-FP-CIT (189 MBq [5.1 mCi]), 100--120 minutes after injection (20-minute emission); \textsuperscript{11}C-MET (420 MBq [11.35 mCi]), 20--30 minutes after injection (10-minute emission); \textsuperscript{18}F-DPA-714 (204 MBq [5.5 mCi]), 60--80 minutes after injection (20-minute emission); \textsuperscript{11}C-PiB and \textsuperscript{18}F-florbetapir, 50--70 minutes after injection; and \textsuperscript{18}F-flortaucipir and \textsuperscript{18}F-florzolotau, 90--110 minutes after injection.

PET images were reconstructed using time-of-flight ordered-subsets expectation maximization with three iterations, 28 subsets, a 30 $\times$ 30-cm field of view, a 192 $\times$ 192 matrix, and a 3.0-mm filter cutoff. Attenuation correction used an atlas-based MRI method combined with Dixon water-fat separation.

Structural T1-weighted MRI was acquired with a three-dimensional gradient-echo sequence: repetition time/echo time, 6.9/2.6 ms; flip angle, 12$^\circ$; field of view, 24 $\times$ 24 cm; matrix, 384 $\times$ 384; and bandwidth, 50 kHz.
\section{Model Development and Inference}\label{sec:s2}
The final QC-trained model was trained from scratch with horizontal flipping disabled to preserve hemispheric labels.

FastSurfer supplied automated T1-weighted MRI labels. The final model predicted 95 foreground labels and background, including 62 cortical parcels and 33 additional tissue/anatomical labels. Evaluation additionally used a harmonized 50-region mapping. Each input was a single PET examination; tracers contributed separate observations. MRI supplied supervisory labels and evaluation references; inference used PET alone.

After iterative rigid alignment to the MNI152 template via the DCCC rigid module, native PET intensities were sampled onto a 1.5-mm isotropic grid using linear interpolation. Training labels were transformed by interpolating separate class-indicator images and selecting the largest interpolated value. Official nnU-Net preprocessing followed. Predicted categorical labels were restored to the original PET grid using the recorded transformations and nearest-neighbor interpolation.

The nnU-Net v2 three-dimensional full-resolution configuration used six resolution stages with 32, 64, 128, 256, 320, and 320 features, two 3 $\times$ 3 $\times$ 3 convolutions per stage, instance normalization, and leaky rectified linear-unit activations. Patch size was 128 $\times$ 192 $\times$ 128 voxels and batch size was two. Training comprised 1000 epochs with 250 updates per epoch, combined Dice/cross-entropy loss, deep supervision, and standard spatial/intensity augmentation. Stochastic gradient descent used Nesterov momentum of 0.99, initial learning rate of 0.01, polynomial decay, and weight decay of 3 $\times$ $10^{-5}$. A GeForce RTX 4090 D GPU was used.

The final scheduled checkpoint from the fixed fold-0 partition was used without cross-fold or independently trained network ensembling. Inference used Gaussian patch aggregation and a tile-step fraction of 0.5, without mirroring-based test-time augmentation. FDG-NeuroSegmenter used the released 52-region fold-0 model, its own native-PET preprocessing and export, mirroring-based augmentation, and tile-step fraction of 0.15. The comparator retained its native preprocessing before harmonized native-space evaluation.

The cumulative-tracer experiment used independently initialized networks with 34 foreground classes plus background at 2-mm isotropic resolution (Table~\ref{tab:s2}). Stage-specific fitting sets were nested within the original participant partitions. The same internal and unseen-tracer test acquisitions were retained across stages. These 34-class estimates used a fixed reference protocol distinct from the final fine-label/common-region benchmark.

The public release stores network weights in FP16. Paired FP32 and FP16 weight-storage experiments used the same checkpoint and MRI-derived references in 629 QC-passed internal test scans from 384 participants. Network calculations used FP32 in both arms. Overall DSC was 0.7217 in both arms across 50 harmonized regions, with an FP16-minus-FP32 change of $-$0.000012 (95\% CI: $-$0.000018, $-$0.000005; Table~\ref{tab:s14}).
\section{Comparator Harmonization}\label{sec:s3}
SPM-MR used SPM12 unified segmentation and inverse deformation to transfer the common atlas via MRI to PET. SynthMorph-MR used learned MRI registration. SynthMorph-PET applied the released registration method directly to PET, rather than a PET-specific network trained in this study. SNBPI used the documented adapted implementation of adaptive probabilistic-atlas normalization. DCCC Morph used the fixed affine/deformable registration model. Direct segmentation methods retained their native label systems before voxel-level mapping to 50 common regions.

The Landau-style PET-template baseline adapted the MRI-free approach cited in the main Methods. Tracer-specific PET templates used up to 200 training participants per tracer, and the DKT95 anatomical atlas was derived from 200 training participants. Sparse tracers used all eligible training participants. PET-only inference used DCCC iterative-rigid initialization and SPM12 OldNorm defaults. Atlas label assignment included background competition. Internal results used tracer-matched templates. ADNI used tracer-matched templates for \textsuperscript{18}F-FDG, \textsuperscript{18}F-florbetapir, \textsuperscript{18}F-flortaucipir, and \textsuperscript{11}C-PiB. For the 81 ADNI \textsuperscript{18}F-florbetaben scans, the \textsuperscript{11}C-PiB template was selected by the lowest retained-cohort SUV error among seven training-derived candidates. For \textsuperscript{11}C-MET and \textsuperscript{18}F-DPA-714, all seven training templates were evaluated, and one template per tracer was selected by the lowest whole-cohort regional uptake error against the MRI-derived reference. The \textsuperscript{18}F-florzolotau template was selected for both tracers and used for all participants and all three metrics. For the additional ADNI tracers, fixed proxies were \textsuperscript{18}F-florbetapir for \textsuperscript{18}F-NAV4694 and \textsuperscript{18}F-flortaucipir for \textsuperscript{18}F-MK6240 and \textsuperscript{18}F-PI2620. For ADNI \textsuperscript{18}F-florbetaben and the unseen WHUH tracers, baseline CIs repeated template selection within each participant-cluster bootstrap resample. Resampling was stratified by tracer and used available region-level measurements. Results appear in Table~\ref{tab:benchmark} and Table~\ref{tab:s3}.

SynthSeg-PET used the official FreeSurfer 7.4.1 SynthSeg 2.0 standard model with cortical parcellation. PET images underwent DCCC two-step rigid initialization and linear resampling to the fixed DCCC physical field at 1-mm resolution. Categorical labels were mapped back to native PET by nearest-neighbor interpolation through the recorded rigid grid. Inference used neither MRI nor reference masks and did not use retraining, fast or robust modes, or quality-based retries. All completed predictions, including poor and all-background outputs, were retained. A missing prediction received DSC = 0 when its reference region was present. HD95 and uptake error were undefined when the region could not be measured and were summarized over available participant-region observations.

\begin{figure}[htbp]
\centering
\includegraphics[width=0.95\textwidth,height=0.75\textheight,keepaspectratio]{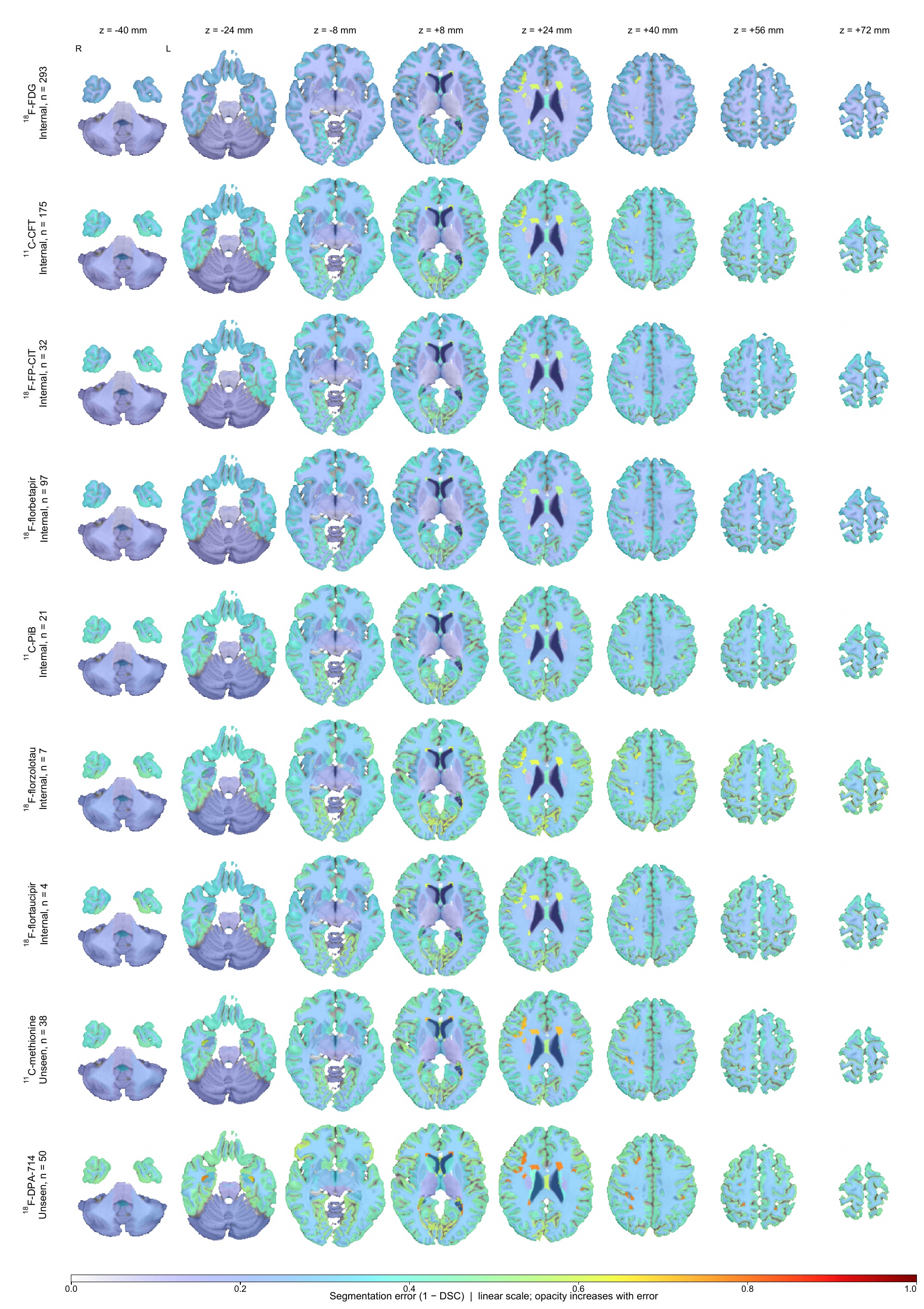}
\caption{\textbf{Regional segmentation error in WHUH.} Colors show 1 minus the participant-weighted mean Dice similarity coefficient across 95 foreground labels. Regional values are displayed on eight axial planes of the Colin27 template. Maps include 629 QC-retained internal scans and 88 unseen-tracer scans.}
\label{fig:s1}
\end{figure}

\begin{figure}[p]
\centering
\includegraphics[width=0.95\textwidth,height=0.82\textheight,keepaspectratio]{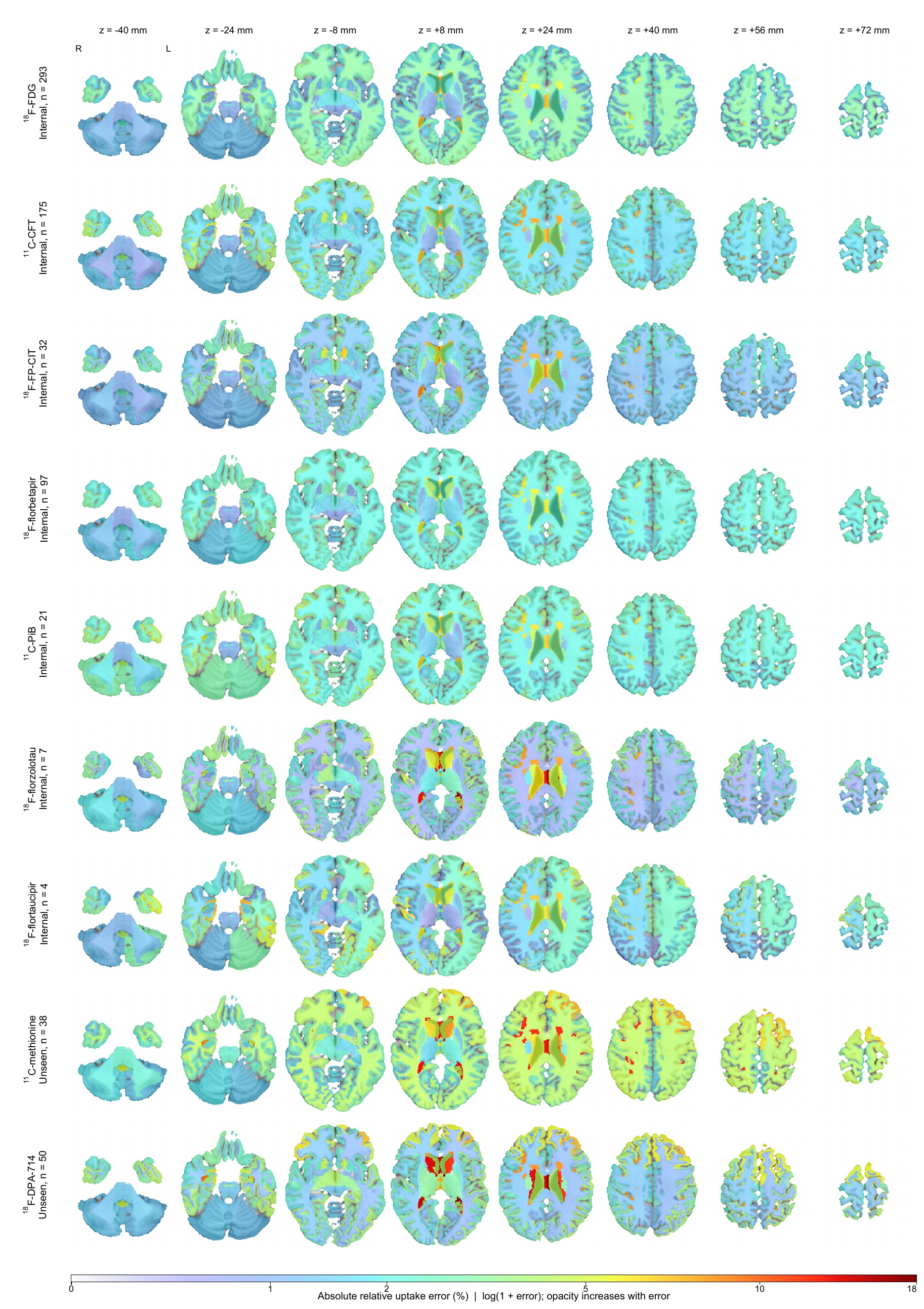}
\caption{\textbf{Regional uptake error in WHUH.} Colors show participant-weighted mean absolute relative uptake error across 95 foreground labels, before reference-region normalization. The cohorts, template, axial planes, and tracer order are the same as in Supplementary Figure~\ref{fig:s1}. Colors use a $\log(1 + \text{error})$ scale. Colorbar labels give error percentages, and cyan marks labels without estimates.}
\label{fig:s2}
\end{figure}

\begin{figure}[p]
\centering
\includegraphics[width=\textwidth,height=0.40\textheight,keepaspectratio]{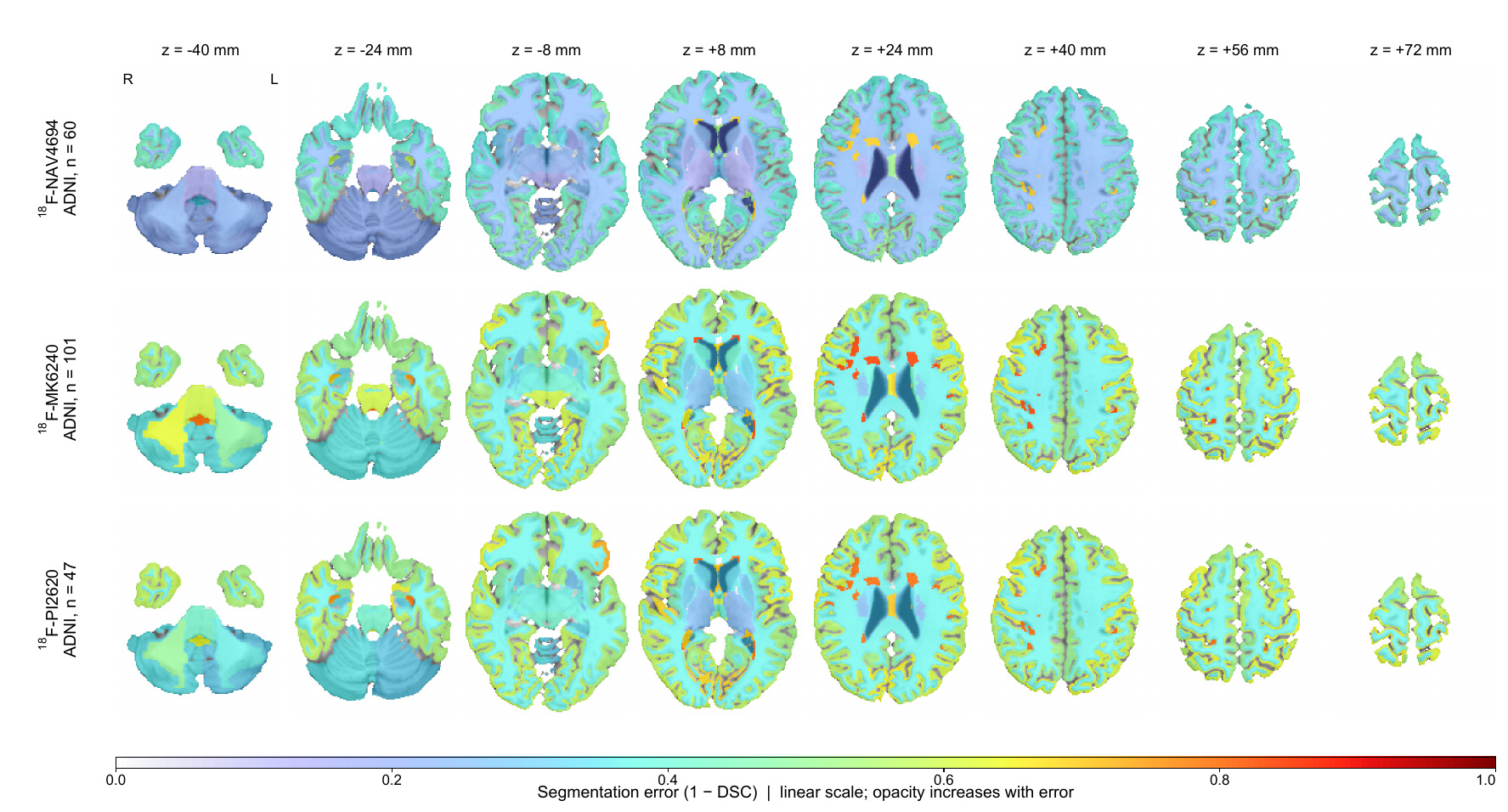}
\caption{\textbf{Regional segmentation error for additional ADNI tracers.} Colors show 1 minus mean Dice similarity coefficient across 95 foreground labels, averaged across participants. Rows show \textsuperscript{18}F-NAV4694, \textsuperscript{18}F-MK6240, and \textsuperscript{18}F-PI2620.}
\label{fig:s3}
\end{figure}

\begin{figure}[p]
\centering
\includegraphics[width=\textwidth,height=0.40\textheight,keepaspectratio]{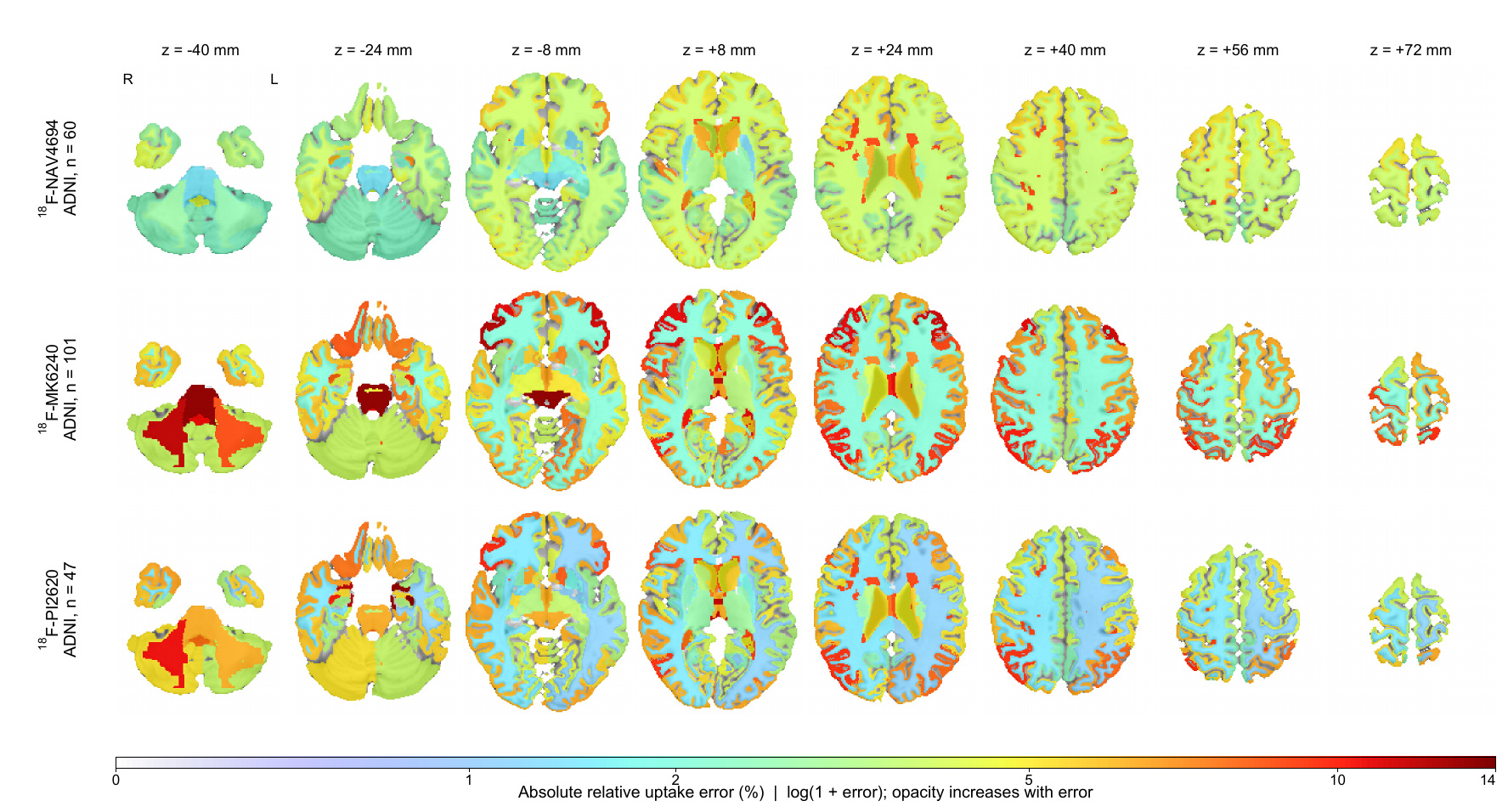}
\caption{\textbf{Regional uptake error for additional ADNI tracers.} Colors show participant-weighted mean absolute relative SUV error across 95 foreground labels for the tracers in Supplementary Figure~\ref{fig:s3}. Colors use a $\log(1 + \text{error})$ scale. Colorbar labels show error percentages from 0\% to 14\%.}
\label{fig:s4}
\end{figure}

For each region, repeated scans were averaged within participant, participants received equal weight, and supported regional estimates were averaged equally. All completed predictions were included, including poor predictions. Undefined endpoints were not imputed. Method-specific failures and endpoint-specific support were retained. Tracer-stratified estimates and erosion sensitivity are reported in Tables~\ref{tab:s3} and~\ref{tab:s4}, because FDG-NeuroSegmenter used dilated reference labels during development. Regional segmentation and uptake-error maps are shown in Figures~\ref{fig:s1}--\ref{fig:s4}.
\section{Uptake Targets and Discrimination Tests}\label{sec:s4}
The CSF concordance analysis used the cohorts, target regions, and cerebellar reference specified in Methods 2.4 of the main text.

For the FTD-versus-AD analysis (7 FTD vs 261 AD participants), the posterior-to-frontotemporal metabolic ratio was defined as the equal-weighted mean of bilateral precuneus, posterior cingulate, and inferior parietal uptake divided by the equal-weighted mean of bilateral superior frontal, rostral anterior cingulate, and entorhinal uptake (each region averaged across bilateral voxels before equal weighting). AUC was restricted to same-acquisition-phase FTD-AD pairings (571 pairs), and paired bootstrap resampling was stratified by acquisition phase and diagnosis.

For the DAT analysis (170 \textsuperscript{11}C-CFT scans from 168 participants [142 positive, 28 negative; 5 indeterminate scans excluded] and 32 \textsuperscript{18}F-FP-CIT scans from 31 participants [24 positive, 8 negative]), hemispheric severity was graded as negative, mild, mild-to-moderate, moderate, moderate-to-severe, or severe across 337 \textsuperscript{11}C-CFT and 62 \textsuperscript{18}F-FP-CIT hemispheres. Ungraded positive scans contributed to binary AUC only. Agreement on the more affected side was evaluated using the exact McNemar test in scans with different grades between hemispheres. Additional hemispheric and asymmetry endpoints are reported in Supplementary Table~\ref{tab:s15}.

For internal imaging-state comparisons of segmentation and uptake error (Supplementary Table~\ref{tab:s11}), visually negative and positive imaging-state labels were derived from fixed clinical report sources. Repeated scans were averaged within participant, and resampling was clustered by participant.

ADNI \textsuperscript{18}F-FDG targets combined bilateral inferior parietal, inferior and middle temporal, posterior cingulate, and precuneus regions. \textsuperscript{18}F-florbetapir used all 62 cortical parcels. \textsuperscript{18}F-flortaucipir combined bilateral entorhinal, fusiform, inferior and middle temporal, parahippocampal, and amygdala regions. Each method used its own native bilateral cerebellar gray. Clinical analyses were performed separately by compound. Lower \textsuperscript{18}F-FDG/dopamine-transporter uptake and higher amyloid/tau uptake defined the expected abnormal direction. Cohen \textit{d} was the positive or cognitively impaired group mean minus the negative or unimpaired group mean, divided by pooled sample SD. Pairwise clinical-stage AUC and Cohen \textit{d} results appear in Tables~\ref{tab:s5} and~\ref{tab:s6}. Confidence intervals for ADNI pairwise stage contrasts used paired participant bootstrap resampling stratified by diagnosis.
\section{Factors Associated with Segmentation Performance}\label{sec:s5}
The cortical analyses used one complete-case scan per participant and tracer family: 1411 \textsuperscript{18}F-FDG, 1384 amyloid, and 712 tau observations. Amyloid included 1125 \textsuperscript{18}F-florbetapir, 184 \textsuperscript{18}F-florbetaben, and 75 \textsuperscript{11}C-PiB observations; tau included 710 \textsuperscript{18}F-flortaucipir and one each of \textsuperscript{18}F-MK6240 and \textsuperscript{18}F-PI2620. Tau slope information therefore arose from \textsuperscript{18}F-flortaucipir.

Coefficients were scaled per 0.10-mm thinner cortex or 0.10-unit higher SUVr; the interaction was scaled per their product. Cortical SUVr used MRI-defined cortex and cerebellar-gray reference, centered within compound. Models adjusted for age, sex, absolute MRI-PET interval, and intracranial volume, with compound intercepts for amyloid and tau. Error coefficients were percentage-point differences.

Apparent SNR was calculated as the native PET mean divided by the sample SD in an MRI-defined bilateral cerebellar white-matter mask eroded by 2 mm. The mask required at least 50 voxels and 0.5 mL. Repeated scans were averaged within participant, tracer, and region before supported regions were averaged for each participant-tracer observation. Ordinary least squares related macro DSC or uptake error to standardized log signal-to-noise ratio and tracer fixed effects. Two-sided cluster-robust Wald tests used finite-sample covariance correction. Unadjusted 95\% CIs used participant-cluster bootstrap resampling. Full pooled estimates are given in Table~\ref{tab:s8}.
\section{Longitudinal Measurements}\label{sec:s6}

\subsection*{Statistical Reporting}

\section*{Supplementary Results S1: Anatomical and Reference Limitations}\label{sec:sres1}
Figure~\ref{fig:robustness}C illustrates cortical volume overestimation in marked atrophy. DCCC Seg and FastSurfer volumes were 520 and 409 mL (+27\%) for \textsuperscript{18}F-FDG (cortical DSC, 0.49; regional uptake error, 4.34\%) and 567 and 387 mL (+46\%) for \textsuperscript{11}C-PiB (cortical DSC, 0.52; regional uptake error, 3.57\%).

In cortical-factor models, \textsuperscript{18}F-FDG and amyloid cortical SUVr were associated with both DSC and uptake error at the six-test threshold ($\alpha$ = .0083 per tracer family; Supplementary Table~\ref{tab:s12}). The thickness-by-SUVr interaction was significant for amyloid cortical DSC (\textit{P} = .006). Tau SUVr associations and the remaining interactions did not reach the corrected threshold.
\clearpage
\section*{Supplementary Tables}
\begin{table}[htbp]
\centering
\caption{Analytical populations.}
\label{tab:s1}
\footnotesize
\begin{tabularx}{\textwidth}{@{}Xlr@{}}
\toprule
\textbf{Analysis} & \textbf{Dataset or tracer} & \textbf{Records, \textit{n}} \\
\midrule
QC-passed training scans & Local, seven tracers & 2,124 \\
Validation scans & Local, seven tracers & 314 \\
QC-passed internal test scans & Local, seven tracers & 629 \\
QC-passed unseen-tracer scans & \textsuperscript{11}C-MET & 38 \\
Unseen-tracer scans & \textsuperscript{18}F-DPA-714 & 50 \\
QC-passed anatomical benchmark scans & ADNI baseline PET/MRI & 1,424 \\
Additional-tracer anatomical benchmark scans & ADNI additional-tracer PET/MRI & 208 \\
Combined anatomical benchmark scans & ADNI combined test cohort & 1,632 \\
Baseline clinical scans & ADNI \textsuperscript{18}F-FDG & 1,422 \\
Baseline clinical scans & ADNI \textsuperscript{18}F-florbetapir & 1,293 \\
Baseline clinical scans & ADNI \textsuperscript{18}F-flortaucipir & 900 \\
Cortical-factor observations & ADNI \textsuperscript{18}F-FDG & 1,411 \\
Cortical-factor observations & ADNI amyloid family & 1,384 \\
Cortical-factor observations & ADNI tau family & 712 \\
Complete hippocampal pairs & ADNI & 1,427 \\
Complete ventricular pairs & ADNI & 1,431 \\
Same-compound SUVr pairs & ADNI \textsuperscript{18}F-FDG & 578 \\
Same-compound SUVr pairs & ADNI \textsuperscript{18}F-florbetapir & 540 \\
Same-compound SUVr pairs & ADNI \textsuperscript{18}F-flortaucipir & 207 \\
CSF A$\beta$\textsubscript{42} pairs & ADNI \textsuperscript{18}F-florbetapir & 800 \\
CSF p-tau pairs & ADNI \textsuperscript{18}F-flortaucipir & 499 \\
FTD versus AD & ADNI \textsuperscript{18}F-FDG & 268 \\
DAT clinical reports & WHUH \textsuperscript{11}C-CFT & 170 \\
DAT clinical reports & WHUH \textsuperscript{18}F-FP-CIT & 32 \\
\bottomrule
\end{tabularx}
\vspace{3pt}
\begin{minipage}{\textwidth}\scriptsize
Records denote scans, complete observations, or longitudinal pairs as specified in the first column. Local development partitions were participant-disjoint. Baseline clinical scans were selected before diagnosis and measurement availability filtering. The follow-up cohort contained 1,451 pairs from 976 participants, including six cross-compound pairs; 1,445 same-compound pairs from 974 participants contributed to compound-specific analyses. ADNI = Alzheimer's Disease Neuroimaging Initiative; \textsuperscript{18}F-FDG = \textsuperscript{18}F-fluorodeoxyglucose; SUVr = standardized uptake value ratio.
\end{minipage}
\end{table}

\begin{table}[htbp]
\centering
\caption{Final and cumulative model configurations.}
\label{tab:s2}
\footnotesize
\begin{tabularx}{\textwidth}{@{}lXX@{}}
\toprule
\textbf{Parameter} & \textbf{Final DCCC Seg} & \textbf{Cumulative-tracer experiments} \\
\midrule
Input & One PET volume & One PET volume \\
Foreground labels & 95 & 34 \\
Isotropic voxel size, mm & 1.5 & 2.0 \\
Resolution stages & 6 & 5 \\
Features by stage & 32, 64, 128, 256, 320, 320 & 32, 64, 128, 256, 320 \\
Patch size, voxels & 128 $\times$ 192 $\times$ 128 & 96 $\times$ 128 $\times$ 96 \\
Batch size & 2 & 4 \\
Optimization updates & 250000 & 250000 per experiment \\
Network initialization & Random & Independent random initialization \\
\bottomrule
\end{tabularx}
\vspace{3pt}
\begin{minipage}{\textwidth}\scriptsize
Each cumulative experiment was initialized independently, with nested development sets and fixed internal and unseen-tracer test sets. \textsuperscript{11}C-MET and \textsuperscript{18}F-DPA-714 were absent from every training stage. The final 95-label model and the coarser 34-label experiments used distinct reference protocols. Additional optimization and inference settings are given in Supplementary Methods~\ref{sec:s2}.
\end{minipage}
\end{table}

\clearpage
\begingroup
\scriptsize
\setlength{\tabcolsep}{4pt}
\setlength{\LTcapwidth}{\textwidth}
\setlength{\LTleft}{0pt}
\setlength{\LTright}{0pt plus 1fill}
\begin{longtable}{@{\extracolsep{\fill}}lccccc@{}}
\caption{Common50 benchmark by cohort and tracer.} \label{tab:s3} \\
\toprule
\textbf{Method} & \textbf{Scans, \textit{n}/\textit{N}} & \textbf{Participants} & \textbf{DSC (95\% CI)} & \textbf{HD95, mm (95\% CI)} & \textbf{SUV error, \% (95\% CI)} \\
\midrule
\endfirsthead
\multicolumn{6}{@{}l}{\footnotesize\textit{Table~\ref{tab:s3} continued from previous page}} \\
\toprule
\textbf{Method} & \textbf{Scans, \textit{n}/\textit{N}} & \textbf{Participants} & \textbf{DSC (95\% CI)} & \textbf{HD95, mm (95\% CI)} & \textbf{SUV error, \% (95\% CI)} \\
\midrule
\endhead
\midrule
\multicolumn{6}{r@{}}{\footnotesize\textit{Continued on next page}} \\
\endfoot
\bottomrule
\endlastfoot
\rowcolor{rowtint}
\multicolumn{6}{@{}l}{\textbf{WHUH internal test (629 scans, 384 participants)}} \\*
\midrule
\addlinespace[4pt]
\multicolumn{6}{@{}l}{\textbf{\textsuperscript{18}F-FDG (\textit{N}=293)}} \\*
\quad SPM-MR & 293/293 & 288 & 0.56 (0.55, 0.56) & 4.75 (4.08, 6.06) & 7.04 (6.53, 7.85) \\
\quad SynthMorph-MR & 293/293 & 288 & 0.59 (0.58, 0.60) & 4.28 (3.98, 4.73) & 5.18 (4.86, 5.63) \\
\quad DCCC Morph & 293/293 & 288 & 0.51 (0.50, 0.51) & 4.55 (4.50, 4.60) & 8.68 (8.45, 8.91) \\
\quad SynthMorph-PET & 293/293 & 288 & 0.49 (0.49, 0.49) & 4.59 (4.54, 4.63) & 5.72 (5.63, 5.80) \\
\quad SNBPI & 290/293 & 285 & 0.50 (0.49, 0.50) & 4.58 (4.52, 4.65) & 6.99 (6.73, 7.24) \\
\quad Landau-style PET template & 293/293 & 288 & 0.63 (0.63, 0.64) & 3.47 (3.44, 3.52) & 3.11 (3.00, 3.23) \\
\quad FDG-NeuroSegmenter & 293/293 & 288 & 0.64 (0.63, 0.65) & 4.20 (3.73, 4.83) & 4.65 (4.58, 4.73) \\
\quad SynthSeg-PET & 293/293 & 288 & 0.58 (0.57, 0.58) & 5.14 (4.85, 5.50) & 6.29 (6.19, 6.40) \\
\quad DCCC Seg & 293/293 & 288 & 0.75 (0.75, 0.75) & 2.07 (2.03, 2.13) & 1.78 (1.72, 1.85) \\
\addlinespace[4pt]
\multicolumn{6}{@{}l}{\textbf{\textsuperscript{11}C-CFT (\textit{N}=175)}} \\*
\quad SPM-MR & 175/175 & 173 & 0.56 (0.54, 0.56) & 4.90 (4.04, 6.22) & 6.57 (5.74, 7.75) \\
\quad SynthMorph-MR & 175/175 & 173 & 0.59 (0.58, 0.60) & 4.42 (3.91, 5.18) & 5.34 (4.78, 6.18) \\
\quad DCCC Morph & 175/175 & 173 & 0.51 (0.50, 0.51) & 4.55 (4.50, 4.61) & 7.82 (7.47, 8.15) \\
\quad SynthMorph-PET & 175/175 & 173 & 0.45 (0.44, 0.45) & 5.09 (5.01, 5.18) & 6.27 (6.13, 6.41) \\
\quad SNBPI & 163/175 & 161 & 0.50 (0.50, 0.51) & 4.58 (4.50, 4.65) & 6.22 (5.91, 6.54) \\
\quad Landau-style PET template & 175/175 & 173 & 0.62 (0.61, 0.62) & 3.65 (3.60, 3.70) & 3.60 (3.46, 3.75) \\
\quad FDG-NeuroSegmenter & 175/175 & 173 & 0.45 (0.41, 0.48) & 14.62 (12.54, 16.80) & 7.90 (7.45, 8.36) \\
\quad SynthSeg-PET & 175/175 & 173 & 0.02 (0.01, 0.02) & 50.74 (49.30, 53.94) & 12.50 (11.54, 13.71) \\
\quad DCCC Seg & 175/175 & 173 & 0.69 (0.68, 0.69) & 2.73 (2.69, 2.77) & 2.22 (2.15, 2.29) \\
\addlinespace[4pt]
\multicolumn{6}{@{}l}{\textbf{\textsuperscript{18}F-FP-CIT (\textit{N}=32)}} \\*
\quad SPM-MR & 32/32 & 31 & 0.56 (0.55, 0.57) & 4.06 (3.97, 4.18) & 5.42 (4.57, 6.45) \\
\quad SynthMorph-MR & 32/32 & 31 & 0.60 (0.58, 0.61) & 3.89 (3.80, 3.99) & 4.63 (3.99, 5.41) \\
\quad DCCC Morph & 32/32 & 31 & 0.50 (0.49, 0.51) & 4.58 (4.47, 4.71) & 6.86 (6.03, 7.91) \\
\quad SynthMorph-PET & 32/32 & 31 & 0.46 (0.45, 0.46) & 5.00 (4.84, 5.17) & 6.06 (5.63, 6.56) \\
\quad SNBPI & 31/32 & 30 & 0.50 (0.48, 0.51) & 4.55 (4.42, 4.70) & 6.56 (5.79, 7.47) \\
\quad Landau-style PET template & 32/32 & 31 & 0.59 (0.58, 0.60) & 3.98 (3.87, 4.10) & 5.11 (4.55, 5.79) \\
\quad FDG-NeuroSegmenter & 32/32 & 31 & 0.17 (0.12, 0.23) & 38.16 (31.66, 44.18) & 29.01 (23.29, 35.13) \\
\quad SynthSeg-PET & 32/32 & 31 & 0.11 (0.07, 0.15) & 41.37 (37.36, 45.08) & 13.34 (11.07, 15.84) \\
\quad DCCC Seg & 32/32 & 31 & 0.70 (0.70, 0.71) & 2.55 (2.49, 2.60) & 1.89 (1.77, 2.03) \\
\addlinespace[4pt]
\multicolumn{6}{@{}l}{\textbf{\textsuperscript{18}F-florbetapir (\textit{N}=97)}} \\*
\quad SPM-MR & 97/97 & 87 & 0.53 (0.51, 0.55) & 6.18 (4.16, 9.87) & 7.31 (5.94, 9.49) \\
\quad SynthMorph-MR & 97/97 & 87 & 0.57 (0.55, 0.59) & 4.53 (3.97, 5.34) & 5.24 (4.72, 5.89) \\
\quad DCCC Morph & 97/97 & 87 & 0.49 (0.48, 0.50) & 4.70 (4.63, 4.78) & 7.29 (6.85, 7.74) \\
\quad SynthMorph-PET & 96/97 & 86 & 0.47 (0.47, 0.48) & 4.70 (4.63, 4.78) & 5.71 (5.42, 6.01) \\
\quad SNBPI & 97/97 & 87 & 0.48 (0.47, 0.49) & 4.67 (4.57, 4.76) & 7.28 (6.79, 7.77) \\
\quad Landau-style PET template & 97/97 & 87 & 0.58 (0.57, 0.59) & 4.00 (3.90, 4.10) & 5.77 (5.32, 6.21) \\
\quad FDG-NeuroSegmenter & 97/97 & 87 & 0.05 (0.04, 0.07) & 69.66 (65.41, 74.28) & 44.03 (39.84, 48.72) \\
\quad SynthSeg-PET & 97/97 & 87 & 0.44 (0.40, 0.47) & 13.07 (10.58, 15.75) & 6.68 (6.37, 6.99) \\
\quad DCCC Seg & 97/97 & 87 & 0.71 (0.70, 0.71) & 2.47 (2.41, 2.53) & 2.13 (2.00, 2.26) \\
\addlinespace[4pt]
\multicolumn{6}{@{}l}{\textbf{\textsuperscript{11}C-PiB (\textit{N}=21)}} \\*
\quad SPM-MR & 21/21 & 20 & 0.54 (0.53, 0.56) & 4.32 (4.16, 4.49) & 5.96 (5.21, 6.81) \\
\quad SynthMorph-MR & 21/21 & 20 & 0.56 (0.52, 0.58) & 4.30 (3.99, 4.75) & 5.16 (4.42, 5.96) \\
\quad DCCC Morph & 21/21 & 20 & 0.49 (0.48, 0.50) & 4.89 (4.69, 5.09) & 7.08 (6.29, 7.93) \\
\quad SynthMorph-PET & 21/21 & 20 & 0.41 (0.38, 0.43) & 6.18 (5.25, 7.58) & 6.11 (5.37, 7.10) \\
\quad SNBPI & 15/21 & 15 & 0.47 (0.45, 0.49) & 4.90 (4.63, 5.19) & 6.91 (6.00, 7.73) \\
\quad Landau-style PET template & 21/21 & 20 & 0.57 (0.53, 0.59) & 4.31 (3.92, 4.95) & 5.13 (4.46, 5.90) \\
\quad FDG-NeuroSegmenter & 21/21 & 20 & 0.21 (0.12, 0.30) & 47.71 (34.28, 62.46) & 25.76 (16.23, 36.70) \\
\quad SynthSeg-PET & 21/21 & 20 & 0.05 (0.01, 0.10) & 45.84 (39.47, 57.17) & 11.56 (10.33, 13.35) \\
\quad DCCC Seg & 21/21 & 20 & 0.67 (0.66, 0.68) & 2.88 (2.75, 3.02) & 2.24 (2.02, 2.50) \\
\addlinespace[4pt]
\multicolumn{6}{@{}l}{\textbf{\textsuperscript{18}F-florzolotau (\textit{N}=7)}} \\*
\quad SPM-MR & 7/7 & 7 & 0.54 (0.52, 0.56) & 4.22 (3.96, 4.48) & 5.76 (4.80, 6.67) \\
\quad SynthMorph-MR & 7/7 & 7 & 0.58 (0.57, 0.60) & 3.95 (3.77, 4.15) & 3.86 (3.15, 4.66) \\
\quad DCCC Morph & 7/7 & 7 & 0.48 (0.45, 0.51) & 4.95 (4.56, 5.31) & 6.88 (5.97, 7.78) \\
\quad SynthMorph-PET & 7/7 & 7 & 0.42 (0.40, 0.44) & 5.56 (5.17, 5.94) & 4.56 (4.15, 4.96) \\
\quad SNBPI & 7/7 & 7 & 0.47 (0.44, 0.50) & 4.91 (4.55, 5.30) & 6.19 (5.11, 7.29) \\
\quad Landau-style PET template & 7/7 & 7 & 0.56 (0.53, 0.58) & 4.33 (4.02, 4.73) & 3.92 (3.51, 4.29) \\
\quad FDG-NeuroSegmenter & 7/7 & 7 & 0.17 (0.06, 0.27) & 64.46 (46.46, 84.07) & 28.53 (17.72, 42.19) \\
\quad SynthSeg-PET & 7/7 & 7 & 0.08 (0.01, 0.20) & 41.21 (28.46, 63.84) & 10.64 (8.79, 12.50) \\
\quad DCCC Seg & 7/7 & 7 & 0.64 (0.60, 0.68) & 3.12 (2.72, 3.57) & 2.20 (1.97, 2.51) \\
\addlinespace[4pt]
\multicolumn{6}{@{}l}{\textbf{\textsuperscript{18}F-flortaucipir (\textit{N}=4)}} \\*
\quad SPM-MR & 4/4 & 4 & 0.54 (0.52, 0.57) & 4.30 (4.06, 4.61) & 5.55 (3.40, 7.15) \\
\quad SynthMorph-MR & 4/4 & 4 & 0.59 (0.57, 0.61) & 3.94 (3.81, 4.13) & 4.42 (2.91, 5.48) \\
\quad DCCC Morph & 4/4 & 4 & 0.47 (0.46, 0.49) & 4.90 (4.65, 5.30) & 7.14 (4.58, 8.87) \\
\quad SynthMorph-PET & 4/4 & 4 & 0.43 (0.40, 0.45) & 5.16 (4.94, 5.37) & 5.02 (3.65, 6.15) \\
\quad SNBPI & 4/4 & 4 & 0.44 (0.42, 0.45) & 5.23 (4.91, 5.64) & 7.51 (4.94, 9.10) \\
\quad Landau-style PET template & 4/4 & 4 & 0.55 (0.46, 0.60) & 4.71 (3.94, 6.06) & 5.84 (3.04, 9.11) \\
\quad FDG-NeuroSegmenter & 4/4 & 4 & 0.30 (0.20, 0.40) & 42.75 (21.01, 64.97) & 21.39 (11.01, 34.24) \\
\quad SynthSeg-PET & 4/4 & 4 & 0.14 (0.04, 0.27) & 38.41 (24.53, 58.32) & 12.02 (9.61, 15.19) \\
\quad DCCC Seg & 4/4 & 4 & 0.66 (0.64, 0.68) & 2.82 (2.63, 3.00) & 2.31 (1.47, 3.16) \\
\addlinespace[4pt]
\rowcolor{rowtint}
\multicolumn{6}{@{}l}{\textbf{ADNI test cohort (1,632 scans, 1,115 participants)}} \\*
\midrule
\addlinespace[4pt]
\multicolumn{6}{@{}l}{\textbf{\textsuperscript{18}F-FDG (\textit{N}=569)}} \\*
\quad SPM-MR & 569/569 & 569 & 0.53 (0.53, 0.54) & 4.55 (4.49, 4.62) & 7.32 (7.14, 7.52) \\
\quad SynthMorph-MR & 569/569 & 569 & 0.61 (0.61, 0.61) & 4.09 (4.07, 4.13) & 4.24 (4.14, 4.34) \\
\quad DCCC Morph & 568/569 & 568 & 0.47 (0.46, 0.47) & 5.19 (5.15, 5.24) & 9.03 (8.86, 9.23) \\
\quad SynthMorph-PET & 569/569 & 569 & 0.44 (0.44, 0.45) & 5.24 (5.20, 5.29) & 5.08 (4.98, 5.18) \\
\quad SNBPI & 464/569 & 464 & 0.48 (0.47, 0.48) & 4.99 (4.93, 5.05) & 7.30 (7.09, 7.51) \\
\quad Landau-style PET template & 569/569 & 569 & 0.54 (0.54, 0.55) & 4.32 (4.28, 4.37) & 4.74 (4.63, 4.85) \\
\quad FDG-NeuroSegmenter & 569/569 & 569 & 0.63 (0.63, 0.64) & 3.67 (3.55, 3.84) & 4.05 (3.98, 4.11) \\
\quad SynthSeg-PET & 569/569 & 569 & 0.45 (0.43, 0.46) & 12.89 (11.98, 13.92) & 6.89 (6.72, 7.07) \\
\quad DCCC Seg & 569/569 & 569 & 0.61 (0.60, 0.61) & 3.25 (3.19, 3.32) & 3.60 (3.49, 3.71) \\
\addlinespace[4pt]
\multicolumn{6}{@{}l}{\textbf{\textsuperscript{18}F-florbetapir (\textit{N}=524)}} \\*
\quad SPM-MR & 524/524 & 524 & 0.54 (0.54, 0.55) & 4.44 (4.38, 4.52) & 6.67 (6.50, 6.86) \\
\quad SynthMorph-MR & 524/524 & 524 & 0.62 (0.62, 0.62) & 4.00 (3.97, 4.03) & 5.38 (5.24, 5.53) \\
\quad DCCC Morph & 524/524 & 524 & 0.48 (0.48, 0.49) & 4.96 (4.92, 5.00) & 7.83 (7.67, 8.00) \\
\quad SynthMorph-PET & 524/524 & 524 & 0.46 (0.45, 0.46) & 5.12 (5.08, 5.16) & 7.34 (7.22, 7.46) \\
\quad SNBPI & 418/524 & 418 & 0.50 (0.50, 0.50) & 4.77 (4.72, 4.81) & 7.11 (6.91, 7.29) \\
\quad Landau-style PET template & 524/524 & 524 & 0.53 (0.53, 0.53) & 4.63 (4.58, 4.69) & 7.48 (7.31, 7.65) \\
\quad FDG-NeuroSegmenter & 524/524 & 524 & 0.06 (0.05, 0.07) & 59.50 (57.70, 61.28) & 46.60 (44.79, 48.49) \\
\quad SynthSeg-PET & 524/524 & 524 & 0.27 (0.26, 0.29) & 21.87 (20.42, 23.41) & 9.26 (8.90, 9.63) \\
\quad DCCC Seg & 524/524 & 524 & 0.63 (0.63, 0.63) & 3.11 (3.07, 3.16) & 4.33 (4.24, 4.42) \\
\addlinespace[4pt]
\multicolumn{6}{@{}l}{\textbf{\textsuperscript{18}F-florbetaben (\textit{N}=81)}} \\*
\quad SPM-MR & 81/81 & 81 & 0.55 (0.54, 0.56) & 4.18 (4.08, 4.28) & 6.70 (6.21, 7.24) \\
\quad SynthMorph-MR & 81/81 & 81 & 0.62 (0.62, 0.63) & 3.79 (3.70, 3.89) & 5.18 (4.78, 5.60) \\
\quad DCCC Morph & 81/81 & 81 & 0.49 (0.48, 0.50) & 4.79 (4.68, 4.90) & 7.85 (7.40, 8.33) \\
\quad SynthMorph-PET & 81/81 & 81 & 0.47 (0.46, 0.48) & 4.88 (4.74, 5.04) & 7.14 (6.86, 7.44) \\
\quad SNBPI & 70/81 & 70 & 0.51 (0.50, 0.52) & 4.51 (4.36, 4.67) & 7.09 (6.66, 7.58) \\
\quad Landau-style PET template & 81/81 & 81 & 0.53 (0.52, 0.55) & 4.78 (4.39, 4.91) & 7.47 (7.04, 7.83) \\
\quad FDG-NeuroSegmenter & 81/81 & 81 & 0.05 (0.04, 0.07) & 60.01 (55.99, 63.96) & 45.36 (41.52, 49.19) \\
\quad SynthSeg-PET & 81/81 & 81 & 0.23 (0.18, 0.27) & 25.69 (22.00, 29.57) & 9.44 (8.74, 10.20) \\
\quad DCCC Seg & 81/81 & 81 & 0.64 (0.63, 0.65) & 2.97 (2.84, 3.11) & 4.38 (4.16, 4.64) \\
\addlinespace[4pt]
\multicolumn{6}{@{}l}{\textbf{\textsuperscript{11}C-PiB (\textit{N}=44)}} \\*
\quad SPM-MR & 44/44 & 44 & 0.53 (0.52, 0.54) & 4.65 (4.52, 4.79) & 6.42 (5.80, 7.06) \\
\quad SynthMorph-MR & 44/44 & 44 & 0.60 (0.60, 0.61) & 4.26 (4.16, 4.36) & 4.39 (4.01, 4.78) \\
\quad DCCC Morph & 44/44 & 44 & 0.44 (0.43, 0.46) & 5.58 (5.37, 5.82) & 7.76 (7.17, 8.35) \\
\quad SynthMorph-PET & 44/44 & 44 & 0.38 (0.36, 0.39) & 6.34 (6.08, 6.65) & 7.20 (6.67, 7.76) \\
\quad SNBPI & 32/44 & 32 & 0.45 (0.43, 0.47) & 5.37 (5.10, 5.68) & 6.72 (6.03, 7.46) \\
\quad Landau-style PET template & 44/44 & 44 & 0.50 (0.48, 0.52) & 4.95 (4.71, 5.26) & 5.97 (5.50, 6.47) \\
\quad FDG-NeuroSegmenter & 44/44 & 44 & 0.26 (0.19, 0.32) & 26.89 (21.10, 33.35) & 20.25 (15.96, 25.14) \\
\quad SynthSeg-PET & 44/44 & 44 & 0.05 (0.02, 0.08) & 43.36 (38.75, 48.20) & 13.65 (11.83, 15.86) \\
\quad DCCC Seg & 44/44 & 44 & 0.54 (0.51, 0.56) & 4.31 (3.98, 4.72) & 5.24 (4.77, 5.84) \\
\addlinespace[4pt]
\multicolumn{6}{@{}l}{\textbf{\textsuperscript{18}F-flortaucipir (\textit{N}=206)}} \\*
\quad SPM-MR & 206/206 & 206 & 0.55 (0.54, 0.55) & 4.27 (4.17, 4.42) & 5.33 (4.96, 5.68) \\
\quad SynthMorph-MR & 206/206 & 206 & 0.62 (0.62, 0.62) & 3.82 (3.77, 3.87) & 3.59 (3.36, 3.80) \\
\quad DCCC Morph & 206/206 & 206 & 0.47 (0.46, 0.47) & 5.11 (5.00, 5.26) & 6.36 (6.00, 6.72) \\
\quad SynthMorph-PET & 206/206 & 206 & 0.40 (0.38, 0.41) & 6.34 (5.92, 6.89) & 5.08 (4.73, 5.49) \\
\quad SNBPI & 158/206 & 158 & 0.47 (0.46, 0.47) & 5.11 (4.93, 5.31) & 6.13 (5.74, 6.57) \\
\quad Landau-style PET template & 206/206 & 206 & 0.51 (0.50, 0.52) & 5.17 (5.01, 5.39) & 5.49 (5.04, 6.00) \\
\quad FDG-NeuroSegmenter & 206/206 & 206 & 0.16 (0.13, 0.18) & 50.56 (47.13, 54.19) & 27.14 (24.58, 30.01) \\
\quad SynthSeg-PET & 206/206 & 206 & 0.04 (0.03, 0.05) & 48.27 (45.47, 50.88) & 14.80 (12.77, 16.87) \\
\quad DCCC Seg & 206/206 & 206 & 0.59 (0.58, 0.60) & 3.55 (3.41, 3.74) & 3.28 (3.01, 3.65) \\
\addlinespace[4pt]
\multicolumn{6}{@{}l}{\textbf{\textsuperscript{18}F-NAV4694 (\textit{N}=60)}} \\*
\quad SPM-MR & 60/60 & 60 & 0.55 (0.54, 0.55) & 4.07 (3.96, 4.18) & 6.55 (5.99, 7.11) \\
\quad SynthMorph-MR & 60/60 & 60 & 0.62 (0.62, 0.63) & 3.56 (3.47, 3.64) & 4.27 (3.90, 4.67) \\
\quad DCCC Morph & 60/60 & 60 & 0.49 (0.49, 0.50) & 4.58 (4.47, 4.70) & 7.36 (6.81, 7.92) \\
\quad SynthMorph-PET & 60/60 & 60 & 0.48 (0.46, 0.49) & 4.71 (4.47, 5.06) & 5.79 (5.45, 6.19) \\
\quad SNBPI & 33/60 & 33 & 0.51 (0.50, 0.52) & 4.47 (4.30, 4.64) & 6.89 (6.26, 7.50) \\
\quad Landau-style PET template & 60/60 & 60 & 0.56 (0.55, 0.57) & 4.23 (4.07, 4.43) & 6.86 (6.35, 7.40) \\
\quad FDG-NeuroSegmenter & 60/60 & 60 & 0.04 (0.02, 0.06) & 71.81 (67.64, 75.86) & 51.14 (46.90, 55.61) \\
\quad SynthSeg-PET & 60/60 & 60 & 0.17 (0.11, 0.23) & 30.18 (24.05, 36.20) [53/60] & 15.43 (12.18, 19.23) [53/60] \\
\quad DCCC Seg & 60/60 & 60 & 0.66 (0.65, 0.67) & 2.78 (2.66, 2.90) & 3.46 (3.23, 3.68) \\
\addlinespace[4pt]
\multicolumn{6}{@{}l}{\textbf{\textsuperscript{18}F-MK6240 (\textit{N}=101)}} \\*
\quad SPM-MR & 101/101 & 101 & 0.55 (0.54, 0.56) & 3.94 (3.86, 4.04) & 4.66 (4.17, 5.17) \\
\quad SynthMorph-MR & 101/101 & 101 & 0.63 (0.62, 0.63) & 3.48 (3.42, 3.55) & 2.94 (2.75, 3.16) \\
\quad DCCC Morph & 101/101 & 101 & 0.47 (0.46, 0.48) & 4.83 (4.75, 4.92) & 6.13 (5.55, 6.75) \\
\quad SynthMorph-PET & 101/101 & 101 & 0.30 (0.27, 0.32) & 11.72 (9.97, 13.77) & 8.41 (7.72, 9.14) \\
\quad SNBPI & 76/101 & 76 & 0.50 (0.49, 0.51) & 4.41 (4.29, 4.53) & 4.79 (4.38, 5.21) \\
\quad Landau-style PET template & 101/101 & 101 & 0.43 (0.42, 0.44) & 6.33 (6.06, 6.60) & 10.44 (9.09, 11.83) \\
\quad FDG-NeuroSegmenter & 101/101 & 101 & 0.02 (0.02, 0.03) & 76.96 (72.82, 80.87) & 91.00 (83.72, 98.68) \\
\quad SynthSeg-PET & 101/101 & 101 & 0.00 (0.00, 0.00) & 77.14 (73.23, 81.54) [43/101] & 37.00 (22.09, 57.98) [43/101] \\
\quad DCCC Seg & 101/101 & 101 & 0.52 (0.51, 0.52) & 4.90 (4.74, 5.08) & 4.82 (4.45, 5.20) \\
\addlinespace[4pt]
\multicolumn{6}{@{}l}{\textbf{\textsuperscript{18}F-PI2620 (\textit{N}=47)}} \\*
\quad SPM-MR & 47/47 & 47 & 0.55 (0.54, 0.55) & 4.26 (4.17, 4.36) & 3.70 (3.41, 3.98) \\
\quad SynthMorph-MR & 47/47 & 47 & 0.63 (0.62, 0.63) & 3.76 (3.69, 3.83) & 2.30 (2.16, 2.44) \\
\quad DCCC Morph & 47/47 & 47 & 0.48 (0.48, 0.49) & 4.86 (4.76, 4.98) & 4.51 (4.07, 4.92) \\
\quad SynthMorph-PET & 47/47 & 47 & 0.29 (0.26, 0.31) & 10.72 (9.33, 12.28) & 7.32 (6.71, 8.14) \\
\quad SNBPI & 38/47 & 38 & 0.50 (0.49, 0.51) & 4.70 (4.53, 4.87) & 3.92 (3.59, 4.27) \\
\quad Landau-style PET template & 47/47 & 47 & 0.40 (0.38, 0.41) & 6.78 (6.46, 7.12) & 9.13 (8.07, 10.25) \\
\quad FDG-NeuroSegmenter & 47/47 & 47 & 0.01 (0.01, 0.01) & 91.99 (87.51, 97.39) & 173.27 (154.57, 195.27) \\
\quad SynthSeg-PET & 47/47 & 47 & 0.00 (0.00, 0.00) & 85.26 (74.65, 95.76) [10/47] & 25.36 (20.07, 38.91) [10/47] \\
\quad DCCC Seg & 47/47 & 47 & 0.52 (0.50, 0.53) & 5.05 (4.78, 5.32) & 4.13 (3.73, 4.56) \\
\addlinespace[4pt]
\multicolumn{6}{@{}l}{\textbf{Longitudinal baselines, pooled (\textit{N}=1,424)}} \\*
\quad SPM-MR & 1,424/1,424 & 961 & 0.54 (0.54, 0.54) & 4.46 (4.41, 4.52) & 6.75 (6.61, 6.89) \\
\quad SynthMorph-MR & 1,424/1,424 & 961 & 0.62 (0.61, 0.62) & 4.02 (3.99, 4.04) & 4.60 (4.51, 4.70) \\
\quad DCCC Morph & 1,423/1,424 & 961 & 0.47 (0.47, 0.47) & 5.10 (5.06, 5.14) & 8.10 (7.96, 8.24) \\
\quad SynthMorph-PET & 1,424/1,424 & 961 & 0.44 (0.44, 0.44) & 5.39 (5.31, 5.50) & 6.09 (5.99, 6.20) \\
\quad SNBPI & 1,142/1,424 & 811 & 0.48 (0.48, 0.49) & 4.92 (4.87, 4.97) & 7.08 (6.93, 7.23) \\
\quad Landau-style PET template & 1,424/1,424 & 961 & 0.53 (0.53, 0.53) & 4.64 (4.57, 4.68) & 6.11 (5.97, 6.25) \\
\quad FDG-NeuroSegmenter & 1,424/1,424 & 961 & 0.31 (0.29, 0.32) & 31.02 (29.56, 32.50) & 23.04 (21.88, 24.27) \\
\quad SynthSeg-PET & 1,424/1,424 & 961 & 0.30 (0.29, 0.31) & 20.84 (19.98, 21.81) [1,330/1,424] & 8.66 (8.41, 8.93) [1,330/1,424] \\
\quad DCCC Seg & 1,424/1,424 & 961 & 0.61 (0.61, 0.62) & 3.28 (3.24, 3.32) & 3.92 (3.84, 4.00) \\
\addlinespace[4pt]
\multicolumn{6}{@{}l}{\textbf{Additional tracers, pooled (\textit{N}=208)}} \\*
\quad SPM-MR & 208/208 & 159 & 0.55 (0.54, 0.55) & 4.04 (3.98, 4.11) & 4.77 (4.44, 5.11) \\
\quad SynthMorph-MR & 208/208 & 159 & 0.63 (0.62, 0.63) & 3.57 (3.52, 3.63) & 3.07 (2.89, 3.26) \\
\quad DCCC Morph & 208/208 & 159 & 0.48 (0.48, 0.48) & 4.77 (4.70, 4.84) & 5.94 (5.57, 6.36) \\
\quad SynthMorph-PET & 208/208 & 159 & 0.33 (0.31, 0.35) & 10.16 (9.09, 11.38) & 7.62 (7.20, 8.10) \\
\quad SNBPI & 147/208 & 126 & 0.50 (0.50, 0.51) & 4.48 (4.39, 4.57) & 4.87 (4.58, 5.20) \\
\quad Landau-style PET template & 208/208 & 159 & 0.45 (0.44, 0.46) & 5.96 (5.76, 6.16) & 9.21 (8.39, 10.09) \\
\quad FDG-NeuroSegmenter & 208/208 & 159 & 0.02 (0.02, 0.03) & 77.57 (74.69, 80.52) & 95.70 (88.00, 103.77) \\
\quad SynthSeg-PET & 208/208 & 159 & 0.04 (0.02, 0.05) & 41.00 (36.78, 45.22) [106/208] & 21.02 (16.35, 26.82) [106/208] \\
\quad DCCC Seg & 208/208 & 159 & 0.55 (0.54, 0.56) & 4.48 (4.32, 4.64) & 4.30 (4.08, 4.54) \\
\addlinespace[4pt]
\rowcolor{rowtint}
\multicolumn{6}{@{}l}{\textbf{WHUH unseen-tracer cohort (88 scans, 88 participants)}} \\*
\midrule
\addlinespace[4pt]
\multicolumn{6}{@{}l}{\textbf{\textsuperscript{11}C-methionine (\textit{N}=38)}} \\*
\quad SPM-MR & 38/38 & 38 & 0.53 (0.52, 0.55) & 4.59 (4.39, 4.83) & 5.51 (4.93, 6.09) \\
\quad SynthMorph-MR & 38/38 & 38 & 0.56 (0.55, 0.58) & 4.45 (4.24, 4.68) & 4.08 (3.60, 4.58) \\
\quad DCCC Morph & 38/38 & 38 & 0.49 (0.47, 0.51) & 5.05 (4.79, 5.34) & 6.79 (6.17, 7.43) \\
\quad SynthMorph-PET & 38/38 & 38 & 0.46 (0.44, 0.47) & 5.23 (5.00, 5.48) & 5.38 (4.99, 5.81) \\
\quad SNBPI & 38/38 & 38 & 0.49 (0.47, 0.51) & 4.97 (4.69, 5.28) & 6.18 (5.49, 6.92) \\
\quad Landau-style PET template & 38/38 & 38 & 0.54 (0.53, 0.56) & 4.74 (4.45, 5.05) & 4.88 (4.30, 5.50) \\
\quad FDG-NeuroSegmenter & 38/38 & 38 & 0.57 (0.53, 0.59) & 19.04 (16.70, 21.60) & 7.81 (6.81, 8.93) \\
\quad SynthSeg-PET & 38/38 & 38 & 0.21 (0.17, 0.25) & 30.34 (26.54, 34.41) & 9.04 (8.28, 9.89) \\
\quad DCCC Seg & 38/38 & 38 & 0.65 (0.63, 0.67) & 3.29 (3.03, 3.60) & 2.91 (2.43, 3.49) \\
\addlinespace[4pt]
\multicolumn{6}{@{}l}{\textbf{\textsuperscript{18}F-DPA-714 (\textit{N}=50)}} \\*
\quad SPM-MR & 50/50 & 50 & 0.53 (0.51, 0.54) & 4.36 (4.24, 4.52) & 4.88 (4.25, 5.59) \\
\quad SynthMorph-MR & 50/50 & 50 & 0.56 (0.54, 0.57) & 4.22 (4.08, 4.41) & 3.73 (3.27, 4.23) \\
\quad DCCC Morph & 50/50 & 50 & 0.48 (0.46, 0.49) & 5.01 (4.84, 5.23) & 5.56 (4.94, 6.22) \\
\quad SynthMorph-PET & 50/50 & 50 & 0.43 (0.41, 0.44) & 5.56 (5.32, 5.81) & 4.35 (4.06, 4.70) \\
\quad SNBPI & 49/50 & 49 & 0.48 (0.46, 0.49) & 4.87 (4.65, 5.11) & 5.12 (4.43, 5.76) \\
\quad Landau-style PET template & 50/50 & 50 & 0.46 (0.42, 0.49) & 5.78 (5.23, 6.52) & 5.36 (4.65, 6.33) \\
\quad FDG-NeuroSegmenter & 50/50 & 50 & 0.18 (0.13, 0.22) & 68.94 (61.22, 78.17) & 93.77 (73.63, 115.69) \\
\quad SynthSeg-PET & 50/50 & 50 & 0.21 (0.16, 0.26) & 31.05 (26.99, 35.28) & 6.27 (5.88, 6.70) \\
\quad DCCC Seg & 50/50 & 50 & 0.60 (0.58, 0.62) & 3.40 (3.23, 3.59) & 3.13 (2.80, 3.50) \\
\end{longtable}
\vspace{-6pt}
\noindent\begin{minipage}{\textwidth}\scriptsize
Counts are valid predictions over retained scans. Participant counts may overlap across tracers. DSC = Dice similarity coefficient; HD95 = symmetric 95th-percentile Hausdorff distance; SUV error is absolute relative regional native-PET uptake error. HD95 and uptake error use measurable regions; bracketed counts indicate reduced measurable scan support. FDG-NeuroSegmenter results for tracers other than \textsuperscript{18}F-FDG are exploratory. Landau-style PET used reference-informed template selection for ADNI \textsuperscript{18}F-florbetaben and the unseen WHUH tracers (Supplementary Methods~\ref{sec:s3}).
\end{minipage}
\endgroup
\vspace{8pt}

\clearpage
\begin{table}[htbp]
\centering
\caption{FDG-NeuroSegmenter erosion sensitivity.}
\label{tab:s4}
\footnotesize
\setlength{\tabcolsep}{4.5pt}
\begin{tabular*}{\textwidth}{@{\extracolsep{\fill}}llcccc@{}}
\toprule
\textbf{Cohort} & \textbf{Condition} & \textbf{Scans, \textit{n}} & \textbf{Participants, \textit{n}} & \textbf{Macro DSC (95\% CI)} & \textbf{\makecell{DSC change, pp\\(95\% CI)}} \\
\midrule
All tracers & Original native prediction & 629 & 384 & 0.46 (0.44, 0.48) & Reference \\
All tracers & Grid round trip only & 629 & 384 & 0.46 (0.44, 0.48) & $-$0.05 ($-$0.06, $-$0.03) \\
All tracers & 1.5-mm erosion & 629 & 384 & 0.41 (0.39, 0.43) & $-$4.04 ($-$4.27, $-$3.82) \\
\textsuperscript{18}F-FDG only & Original native prediction & 293 & 288 & 0.64 (0.63, 0.65) & Reference \\
\textsuperscript{18}F-FDG only & Grid round trip only & 293 & 288 & 0.64 (0.63, 0.65) & $-$0.11 ($-$0.11, $-$0.10) \\
\textsuperscript{18}F-FDG only & 1.5-mm erosion & 293 & 288 & 0.60 (0.59, 0.61) & $-$3.52 ($-$3.63, $-$3.41) \\
\bottomrule
\end{tabular*}
\vspace{3pt}
\begin{minipage}{\textwidth}\scriptsize
All conditions used the released single-fold native-PET predictions and the same undilated MRI-derived references. Each ROI was independently eroded by a fixed 1.5-mm radius on the recorded rigid-aligned 1.5-mm grid, then restored to native PET space by nearest-neighbor interpolation. The grid-round-trip condition omitted erosion. See Supplementary Methods~\ref{sec:s3} for metric aggregation. Change equals condition minus original DSC, multiplied by 100, in percentage points (pp). The \textsuperscript{18}F-FDG subset is contained within the all-tracer cohort. ROI = region of interest; DSC = Dice similarity coefficient.
\end{minipage}
\end{table}

\begin{table}[htbp]
\centering
\caption{ADNI pairwise clinical-stage AUC.}
\label{tab:s5}
\scriptsize
\setlength{\tabcolsep}{4pt}
\begin{tabular*}{\textwidth}{@{\extracolsep{\fill}}llccccc@{}}
\toprule
\textbf{Tracer} & \textbf{Contrast} & \textbf{\makecell{\textit{n} lower /\\higher}} & \textbf{Morph AUC (95\% CI)} & \textbf{Seg AUC (95\% CI)} & \textbf{$\Delta$AUC (95\% CI)} & \textbf{Raw \textit{P}} \\
\midrule
\textsuperscript{18}F-FDG & CN vs AD & 391/286 & 0.86 (0.83, 0.88) & 0.88 (0.86, 0.91) & 0.026 (0.010, 0.043) & \textbf{.002} \\
\textsuperscript{18}F-FDG & CN vs MCI & 391/745 & 0.62 (0.58, 0.65) & 0.64 (0.61, 0.67) & 0.023 (0.004, 0.043) & .02 \\
\textsuperscript{18}F-FDG & MCI vs AD & 745/286 & 0.76 (0.72, 0.79) & 0.78 (0.75, 0.81) & 0.026 (0.009, 0.043) & \textbf{.002} \\
\textsuperscript{18}F-florbetapir & CN vs AD & 540/197 & 0.82 (0.78, 0.86) & 0.84 (0.80, 0.88) & 0.017 (0.007, 0.026) & \textbf{$<$~.001} \\
\textsuperscript{18}F-florbetapir & CN vs MCI & 540/556 & 0.65 (0.62, 0.69) & 0.65 (0.62, 0.68) & $-$0.006 ($-$0.018, 0.006) & .33 \\
\textsuperscript{18}F-florbetapir & MCI vs AD & 556/197 & 0.69 (0.64, 0.73) & 0.71 (0.67, 0.76) & 0.028 (0.017, 0.040) & \textbf{$<$~.001} \\
\textsuperscript{18}F-flortaucipir & CN vs AD & 529/94 & 0.85 (0.80, 0.90) & 0.86 (0.81, 0.91) & 0.010 ($-$0.008, 0.030) & .28 \\
\textsuperscript{18}F-flortaucipir & CN vs MCI & 529/277 & 0.66 (0.61, 0.70) & 0.66 (0.62, 0.70) & 0.001 ($-$0.017, 0.019) & .90 \\
\textsuperscript{18}F-flortaucipir & MCI vs AD & 277/94 & 0.72 (0.66, 0.78) & 0.74 (0.68, 0.80) & 0.0152 ($-$0.0001, 0.0310) & .055 \\
\bottomrule
\end{tabular*}
\vspace{3pt}
\begin{minipage}{\textwidth}\scriptsize
One earliest retained PET examination per participant and tracer family was selected before diagnosis and measurement availability filtering. The nearest valid official diagnosis within 180 days defined clinical stage. CN does not require biomarker negativity. AD required recorded Alzheimer etiology. Both methods used identical participants. Target regions and each method's own bilateral cerebellar-gray reference match Supplementary Methods~\ref{sec:s4}. No partial-volume correction was applied. Participants may contribute to more than one tracer family. Higher disease scores correspond to lower \textsuperscript{18}F-FDG SUVr and higher amyloid/tau SUVr. $\Delta$AUC = Seg minus Morph. Bold marks Bonferroni significance ($\alpha = .0056$ for nine comparisons). CN = cognitively unimpaired; MCI = mild cognitive impairment; AD = Alzheimer's disease dementia; AUC = area under the receiver operating characteristic curve.
\end{minipage}
\end{table}

\begin{table}[htbp]
\centering
\caption{ADNI pairwise clinical-stage Cohen \textit{d}.}
\label{tab:s6}
\scriptsize
\setlength{\tabcolsep}{3.5pt}
\begin{tabular*}{\textwidth}{@{\extracolsep{\fill}}llccccc@{}}
\toprule
\textbf{Tracer} & \textbf{Contrast} & \textbf{\makecell{\textit{n} lower /\\higher}} & \textbf{Morph \textit{d} (95\% CI)} & \textbf{Seg \textit{d} (95\% CI)} & \textbf{\makecell{Direction-aligned\\\textit{d} gain (95\% CI)}} & \textbf{Raw \textit{P}} \\
\midrule
\textsuperscript{18}F-FDG & CN vs AD & 391/286 & $-$1.46 ($-$1.66, $-$1.29) & $-$1.70 ($-$1.89, $-$1.54) & 0.24 (0.12, 0.36) & \textbf{$<$~.001} \\
\textsuperscript{18}F-FDG & CN vs MCI & 391/745 & $-$0.41 ($-$0.53, $-$0.29) & $-$0.48 ($-$0.61, $-$0.36) & 0.08 (0.01, 0.15) & .03 \\
\textsuperscript{18}F-FDG & MCI vs AD & 745/286 & $-$0.99 ($-$1.13, $-$0.85) & $-$1.12 ($-$1.26, $-$0.98) & 0.13 (0.05, 0.20) & \textbf{$<$~.001} \\
\textsuperscript{18}F-florbetapir & CN vs AD & 540/197 & 1.36 (1.14, 1.61) & 1.57 (1.33, 1.84) & 0.21 (0.13, 0.29) & \textbf{$<$~.001} \\
\textsuperscript{18}F-florbetapir & CN vs MCI & 540/556 & 0.58 (0.46, 0.70) & 0.59 (0.47, 0.71) & 0.01 ($-$0.03, 0.05) & .53 \\
\textsuperscript{18}F-florbetapir & MCI vs AD & 556/197 & 0.64 (0.47, 0.82) & 0.78 (0.60, 0.97) & 0.14 (0.09, 0.19) & \textbf{$<$~.001} \\
\textsuperscript{18}F-flortaucipir & CN vs AD & 529/94 & 2.13 (1.77, 2.57) & 2.20 (1.85, 2.63) & 0.07 ($-$0.02, 0.16) & .15 \\
\textsuperscript{18}F-flortaucipir & CN vs MCI & 529/277 & 0.69 (0.55, 0.83) & 0.70 (0.56, 0.84) & 0.01 ($-$0.03, 0.05) & .58 \\
\textsuperscript{18}F-flortaucipir & MCI vs AD & 277/94 & 0.85 (0.58, 1.17) & 0.92 (0.64, 1.23) & 0.07 (0.02, 0.13) & .007 \\
\bottomrule
\end{tabular*}
\vspace{3pt}
\begin{minipage}{\textwidth}\scriptsize
Cohort definitions and target and reference regions match Supplementary Table~\ref{tab:s5}. Signed Cohen \textit{d} is higher-stage minus lower-stage mean SUVr divided by pooled sample SD. Direction-aligned gain is Morph \textit{d} minus Seg \textit{d} for \textsuperscript{18}F-FDG, and Seg \textit{d} minus Morph \textit{d} for amyloid/tau; positive gain indicates stronger separation in the expected direction. Bold marks Bonferroni significance ($\alpha = .0056$ for nine comparisons). CN = cognitively unimpaired; MCI = mild cognitive impairment; AD = Alzheimer's disease dementia.
\end{minipage}
\end{table}

\begin{table}[htbp]
\centering
\caption{Longitudinal SUVr change and expected direction.}
\label{tab:s7}
\scriptsize
\setlength{\tabcolsep}{4pt}
\begin{tabular*}{\textwidth}{@{\extracolsep{\fill}}lccccc@{}}
\toprule
\textbf{Tracer / endpoint} & \textbf{Pairs} & \textbf{DCCC Morph} & \textbf{DCCC Seg} & \textbf{Seg $-$ Morph (95\% CI)} & \textbf{Raw \textit{P}} \\
\midrule
\multicolumn{6}{@{}l}{\textbf{Mean annual change (SUVr/year)}} \\
\quad \textsuperscript{18}F-FDG & 578 & $-$0.0118 ($-$0.0146, $-$0.0093) & $-$0.0109 ($-$0.0131, $-$0.0089) & 0.0009 ($-$0.0005, 0.0024) & .22 \\
\quad \textsuperscript{18}F-florbetapir & 540 & 0.0003 ($-$0.0064, 0.0070) & 0.0035 ($-$0.0035, 0.0104) & 0.0032 (0.0006, 0.0055) & .01 \\
\quad \textsuperscript{18}F-flortaucipir & 207 & 0.0175 (0.0119, 0.0232) & 0.0202 (0.0138, 0.0268) & 0.0028 ($-$0.0001, 0.0056) & .06 \\
\addlinespace[4pt]
\multicolumn{6}{@{}l}{\textbf{Expected direction, \textit{n}/\textit{N} (\%)}} \\
\quad \textsuperscript{18}F-FDG & 578 & 368/578 (63.7\%) & 383/578 (66.3\%) & 2.60 ($-$0.52, 5.71) & .13 \\
\quad \textsuperscript{18}F-florbetapir & 540 & 273/540 (50.6\%) & 295/540 (54.6\%) & 4.07 (1.30, 6.85) & \textbf{.008} \\
\quad \textsuperscript{18}F-flortaucipir & 207 & 143/207 (69.1\%) & 148/207 (71.5\%) & 2.42 ($-$3.38, 8.70) & .52 \\
\bottomrule
\end{tabular*}
\vspace{3pt}
\begin{minipage}{\textwidth}\scriptsize
Mean annual changes are in SUVr/year. Direction rows give \textit{n}/\textit{N} (\%). Expected direction is \textsuperscript{18}F-FDG decrease or amyloid/tau increase. Differences are Seg minus Morph, in SUVr/year or percentage points. Each method uses its own native bilateral cerebellar-gray reference and the targets in Supplementary Methods~\ref{sec:s4}. Bold marks Bonferroni significance ($\alpha = .0083$ for six comparisons). The longitudinal cohort contains 1,451 pairs/976 participants, of which 1,445 same-compound pairs/974 participants enter compound-specific analyses. The table displays \textsuperscript{18}F-FDG, \textsuperscript{18}F-florbetapir, and \textsuperscript{18}F-flortaucipir. Each compound contributes one pair per participant; participants may contribute to multiple compounds.
\end{minipage}
\end{table}

\begin{table}[htbp]
\centering
\caption{Apparent signal-to-noise ratio and DCCC Seg performance.}
\label{tab:s8}
\footnotesize
\begin{tabularx}{\textwidth}{@{}Xccccc@{}}
\toprule
\textbf{Outcome} & \textbf{Participants} & \textbf{Scans} & \textbf{Adjusted $\beta$} & \textbf{95\% CI} & \textbf{Raw \textit{P}} \\
\midrule
Macro DSC & 384 & 629 & $-$0.001 & ($-$0.005, 0.003) & .68 \\
Macro absolute uptake error (\%) & 384 & 629 & $-$0.09 & ($-$0.16, $-$0.02) & \textbf{.009} \\
\bottomrule
\end{tabularx}
\vspace{3pt}
\begin{minipage}{\textwidth}\scriptsize
Adjusted $\beta$ is the change per 1-SD increase in log apparent signal-to-noise ratio, adjusted for tracer. Uptake-error coefficients are percentage-point differences. The Bonferroni threshold was $\alpha = .025$ for two endpoints. Bold marks Bonferroni significance.
\end{minipage}
\end{table}

\begin{table}[htbp]
\centering
\caption{Hippocampal volume agreement by tracer family.}
\label{tab:s9}
\scriptsize
\setlength{\tabcolsep}{4pt}
\begin{tabular*}{\textwidth}{@{\extracolsep{\fill}}llcccc@{}}
\toprule
\textbf{Tracer family} & \textbf{Method} & \textbf{Baseline ICC(A,1)} & \textbf{Baseline \textit{r}} & \textbf{\makecell{Annual-change\\ICC(A,1)}} & \textbf{\makecell{Annual-change\\\textit{r}}} \\
\midrule
\textsuperscript{18}F-FDG & MRI FastSurfer & 0.92 (0.91, 0.94) & 0.96 (0.95, 0.97) & 0.25 (0.13, 0.40) & 0.25 (0.14, 0.40) \\
\textsuperscript{18}F-FDG & DCCC Morph & 0.11 (0.08, 0.14) & 0.34 (0.27, 0.41) & $-$0.05 ($-$0.11, 0.01) & $-$0.06 ($-$0.14, 0.02) \\
\textsuperscript{18}F-FDG & DCCC Seg & 0.46 (0.42, 0.50) & 0.79 (0.75, 0.82) & 0.13 (0.03, 0.22) & 0.13 (0.04, 0.23) \\
\addlinespace[3pt]
A$\beta$ family & MRI FastSurfer & 0.91 (0.89, 0.93) & 0.96 (0.94, 0.97) & 0.30 (0.18, 0.43) & 0.31 (0.19, 0.43) \\
A$\beta$ family & DCCC Morph & 0.16 (0.11, 0.20) & 0.28 (0.21, 0.34) & 0.03 ($-$0.04, 0.10) & 0.03 ($-$0.05, 0.12) \\
A$\beta$ family & DCCC Seg & 0.44 (0.37, 0.52) & 0.53 (0.42, 0.64) & 0.01 ($-$0.02, 0.04) & 0.01 ($-$0.03, 0.06) \\
\addlinespace[3pt]
Tau family & MRI FastSurfer & 0.91 (0.88, 0.93) & 0.96 (0.93, 0.98) & 0.35 (0.20, 0.53) & 0.35 (0.21, 0.54) \\
Tau family & DCCC Morph & 0.11 (0.06, 0.17) & 0.30 (0.16, 0.42) & 0.10 ($-$0.03, 0.23) & 0.14 ($-$0.05, 0.33) \\
Tau family & DCCC Seg & 0.29 (0.22, 0.36) & 0.58 (0.48, 0.67) & 0.07 ($-$0.06, 0.22) & 0.09 ($-$0.07, 0.26) \\
\bottomrule
\end{tabular*}
\vspace{3pt}
\begin{minipage}{\textwidth}\scriptsize
Values are estimates (95\% CIs). Observation or pair counts/unique participants for \textsuperscript{18}F-FDG, amyloid, and tau, respectively: 569/569, 653/653, and 205/205. Baseline and annualized changes use the same structure-specific complete longitudinal cohort. Volume is measured in mL and annual change in mL/year. PET and official MRI changes use their respective actual visit intervals. Participants may appear in multiple tracer families. The reference comprises official automated ADNI longitudinal FreeSurfer measurements. FastSurfer and DCCC Seg were applied independently at each visit. ICC(A,1) measures absolute agreement; \textit{r} is Pearson correlation. A$\beta$ = amyloid beta.
\end{minipage}
\end{table}

\begin{table}[htbp]
\centering
\caption{Lateral ventricular volume agreement by tracer family.}
\label{tab:s10}
\scriptsize
\setlength{\tabcolsep}{4pt}
\begin{tabular*}{\textwidth}{@{\extracolsep{\fill}}llcccc@{}}
\toprule
\textbf{Tracer family} & \textbf{Method} & \textbf{Baseline ICC(A,1)} & \textbf{Baseline \textit{r}} & \textbf{\makecell{Annual-change\\ICC(A,1)}} & \textbf{\makecell{Annual-change\\\textit{r}}} \\
\midrule
\textsuperscript{18}F-FDG & MRI FastSurfer & 1.00 (0.99, 1.00) & 1.00 (1.00, 1.00) & 0.97 (0.95, 0.98) & 0.97 (0.95, 0.98) \\
\textsuperscript{18}F-FDG & DCCC Morph & 0.05 (0.04, 0.06) & 0.63 (0.59, 0.67) & 0.04 (0.02, 0.05) & 0.22 (0.14, 0.31) \\
\textsuperscript{18}F-FDG & DCCC Seg & 0.98 (0.97, 0.98) & 0.99 (0.98, 0.99) & 0.82 (0.78, 0.86) & 0.83 (0.78, 0.87) \\
\addlinespace[3pt]
A$\beta$ family & MRI FastSurfer & 1.00 (0.99, 1.00) & 1.00 (0.99, 1.00) & 0.95 (0.91, 0.98) & 0.95 (0.91, 0.98) \\
A$\beta$ family & DCCC Morph & 0.06 (0.05, 0.07) & 0.65 (0.58, 0.71) & 0.05 (0.03, 0.07) & 0.18 (0.10, 0.27) \\
A$\beta$ family & DCCC Seg & 0.96 (0.94, 0.97) & 0.98 (0.96, 0.99) & 0.63 (0.48, 0.75) & 0.67 (0.55, 0.77) \\
\addlinespace[3pt]
Tau family & MRI FastSurfer & 1.00 (1.00, 1.00) & 1.00 (1.00, 1.00) & 0.96 (0.93, 0.99) & 0.97 (0.93, 0.99) \\
Tau family & DCCC Morph & 0.06 (0.05, 0.08) & 0.74 (0.68, 0.79) & 0.03 ($-$0.01, 0.06) & 0.11 ($-$0.06, 0.27) \\
Tau family & DCCC Seg & 0.98 (0.97, 0.99) & 0.98 (0.97, 0.99) & 0.70 (0.60, 0.81) & 0.76 (0.67, 0.85) \\
\bottomrule
\end{tabular*}
\vspace{3pt}
\begin{minipage}{\textwidth}\scriptsize
Values are estimates (95\% CIs). Observation or pair counts/unique participants for \textsuperscript{18}F-FDG, amyloid, and tau, respectively: 569/569, 656/656, and 206/206. Baseline and annualized changes use the same structure-specific complete longitudinal cohort. Volume is measured in mL and annual change in mL/year. PET and official MRI changes use their respective actual visit intervals. Participants may appear in multiple tracer families. The reference comprises official automated ADNI longitudinal FreeSurfer measurements. FastSurfer and DCCC Seg were applied independently at each visit. ICC(A,1) measures absolute agreement; \textit{r} is Pearson correlation. A$\beta$ = amyloid beta.
\end{minipage}
\end{table}

\clearpage
\begin{table}[htbp]
\centering
\caption{Segmentation and uptake error by imaging state.}
\label{tab:s11}
\scriptsize
\setlength{\tabcolsep}{3pt}
\begin{tabular*}{\textwidth}{@{\extracolsep{\fill}}llcccccc@{}}
\toprule
\textbf{Tracer} & \textbf{Outcome} & \textbf{\makecell{Negative\\scans / part.}} & \textbf{\makecell{Positive\\scans / part.}} & \textbf{\makecell{Negative\\(95\% CI)}} & \textbf{\makecell{Positive\\(95\% CI)}} & \textbf{\makecell{Positive $-$ negative\\(95\% CI)}} & \textbf{Raw \textit{P}} \\
\midrule
\textsuperscript{18}F-FDG & DSC & 38 / 38 & 255 / 250 & 0.742 (0.727, 0.756) & 0.753 (0.749, 0.756) & 0.010 ($-$0.004, 0.026) & .06 \\
 & SUV error, \% & 38 / 38 & 255 / 250 & 1.98 (1.75, 2.25) & 1.75 (1.69, 1.81) & $-$0.233 ($-$0.499, $-$0.001) & .02 \\
\addlinespace[2.5pt]
\textsuperscript{11}C-CFT & DSC & 32 / 32 & 143 / 141 & 0.691 (0.684, 0.697) & 0.686 (0.682, 0.690) & $-$0.004 ($-$0.012, 0.003) & .31 \\
 & SUV error, \% & 32 / 32 & 143 / 141 & 2.15 (1.99, 2.31) & 2.23 (2.15, 2.32) & 0.09 ($-$0.10, 0.25) & .39 \\
\addlinespace[2.5pt]
\textsuperscript{18}F-FP-CIT & DSC & 9 / 9 & 23 / 22 & 0.706 (0.692, 0.720) & 0.703 (0.697, 0.711) & $-$0.003 ($-$0.017, 0.013) & .65 \\
 & SUV error, \% & 9 / 9 & 23 / 22 & 1.90 (1.64, 2.26) & 1.89 (1.76, 2.03) & $-$0.01 ($-$0.39, 0.30) & .96 \\
\addlinespace[2.5pt]
\textsuperscript{18}F-florbetapir & DSC & 44 / 41 & 53 / 50 & 0.720 (0.708, 0.730) & 0.696 (0.688, 0.704) & $-$0.024 ($-$0.037, $-$0.009) & \textbf{$<$~.001} \\
 & SUV error, \% & 44 / 41 & 53 / 50 & 2.31 (2.09, 2.54) & 1.97 (1.81, 2.13) & $-$0.34 ($-$0.61, $-$0.05) & .02 \\
\addlinespace[2.5pt]
\textsuperscript{11}C-PiB & DSC & 11 / 10 & 10 / 10 & 0.670 (0.649, 0.689) & 0.670 (0.658, 0.683) & 0.001 ($-$0.024, 0.026) & .96 \\
 & SUV error, \% & 11 / 10 & 10 / 10 & 2.34 (1.98, 2.73) & 2.14 (1.90, 2.40) & $-$0.20 ($-$0.65, 0.24) & .43 \\
\addlinespace[2.5pt]
\textsuperscript{18}F-florzolotau & DSC & 5 / 5 & 2 / 2 & 0.635 & 0.668 & 0.034 & --- \\
 & SUV error, \% & 5 / 5 & 2 / 2 & 2.28 & 2.00 & $-$0.28 & --- \\
\addlinespace[2.5pt]
\textsuperscript{18}F-flortaucipir & DSC & 0 / 0 & 4 / 4 & --- & 0.664 & --- & --- \\
 & SUV error, \% & 0 / 0 & 4 / 4 & --- & 2.31 & --- & --- \\
\bottomrule
\end{tabular*}
\vspace{3pt}
\begin{minipage}{\textwidth}\scriptsize
WHUH internal test set after reference-label quality control (629 scans from 384 participants), using the same DCCC Seg checkpoint, MRI-derived references, and 50-region Common50 ontology as Supplementary Table~\ref{tab:s3}. Scans are averaged within each participant and ROI, followed by equal weighting of participants and supported ROIs. Participants may contribute scans to both states. The four reference-quality exclusions included the sole negative \textsuperscript{18}F-flortaucipir scan. Unadjusted 95\% CIs use 1,000 participant-cluster bootstrap draws. Raw two-sided \textit{P} values derive from 5,000 participant-aware permutations. Bold marks Bonferroni significance ($\alpha = .005$ for 10 comparisons: five tracers $\times$ two outcomes). Groups with fewer than five participants in either state are descriptive. An em dash denotes an unavailable estimate or test. DSC = Dice similarity coefficient; part. = participants; ROI = region of interest; SUV = standardized uptake value; WHUH = Wuhan Union Hospital. SUV error is absolute relative error in native-PET mean uptake; differences in SUV error are in percentage points.
\end{minipage}
\end{table}

\begin{table}[htbp]
\centering
\caption{Factors associated with cortical segmentation agreement and uptake error.}
\label{tab:s12}
\scriptsize
\setlength{\tabcolsep}{4.5pt}
\begin{tabularx}{\textwidth}{@{}lXcccc@{}}
\toprule
 & & \multicolumn{2}{c}{\textbf{Cortical DSC}} & \multicolumn{2}{c}{\textbf{SUV error (\%)}} \\
\cmidrule(lr){3-4}\cmidrule(lr){5-6}
\textbf{Tracer family} & \textbf{Factor} & \textbf{$\beta$ (95\% CI)} & \textbf{Raw \textit{P}} & \textbf{$\beta$ (95\% CI)} & \textbf{Raw \textit{P}} \\
\midrule
\textsuperscript{18}F-FDG & 0.10 mm thinner cortex & $-$0.012 ($-$0.015, $-$0.009) & \textbf{$<$~.001} & $-$0.20 ($-$0.59, 0.19) & .32 \\
 & 0.10 higher cortical SUVr & 0.019 (0.012, 0.027) & \textbf{$<$~.001} & $-$1.97 ($-$3.17, $-$0.76) & \textbf{.001} \\
 & Thickness $\times$ SUVr interaction & $-$0.002 ($-$0.007, 0.003) & .34 & 0.30 ($-$0.46, 1.06) & .43 \\
\addlinespace[3pt]
A$\beta$ & 0.10 mm thinner cortex & $-$0.016 ($-$0.018, $-$0.014) & \textbf{$<$~.001} & 0.17 (0.04, 0.30) & .010 \\
 & 0.10 higher cortical SUVr & $-$0.002 ($-$0.003, $-$0.001) & \textbf{$<$~.001} & $-$0.17 ($-$0.22, $-$0.12) & \textbf{$<$~.001} \\
 & Thickness $\times$ SUVr interaction & 0.0010 (0.0003, 0.0016) & \textbf{.006} & $-$0.03 ($-$0.07, 0.01) & .09 \\
\addlinespace[3pt]
Tau & 0.10 mm thinner cortex & $-$0.017 ($-$0.021, $-$0.013) & \textbf{$<$~.001} & 0.38 (0.06, 0.70) & .02 \\
 & 0.10 higher cortical SUVr & $-$0.002 ($-$0.005, 0.002) & .32 & 0.17 ($-$0.05, 0.39) & .12 \\
 & Thickness $\times$ SUVr interaction & 0.001 ($-$0.001, 0.003) & .34 & $-$0.05 ($-$0.20, 0.10) & .49 \\
\bottomrule
\end{tabularx}
\vspace{3pt}
\begin{minipage}{\textwidth}\scriptsize
Coefficients have 95\% CIs. Main effects are mutually adjusted; the interaction is from the thickness $\times$ SUVr model, per (0.10 mm thinner cortex $\times$ 0.10 higher SUVr). Uptake-error coefficients are percentage-point differences. Models adjust for age, sex, absolute MRI-PET interval and intracranial volume, with compound intercepts for A$\beta$ and tau. SUVr uses MRI-defined cortex and cerebellar gray. \textit{Raw P values are two-sided. Bold marks Bonferroni significance ($\alpha = .0083$ for six comparisons per tracer family: two outcomes $\times$ three effects).} DSC = Dice similarity coefficient; SUV = standardized uptake value; SUVr = SUV ratio; A$\beta$ = amyloid beta.
\end{minipage}
\end{table}

\begin{table}[htbp]
\centering
\caption{Baseline and longitudinal volume agreement with official MRI in ADNI.}
\label{tab:s13}
\scriptsize
\setlength{\tabcolsep}{4pt}
\begin{tabular*}{\textwidth}{@{\extracolsep{\fill}}llcccc@{}}
\toprule
 & & \multicolumn{2}{c}{\textbf{Baseline}} & \multicolumn{2}{c}{\textbf{Longitudinal}} \\
\cmidrule(lr){3-4}\cmidrule(lr){5-6}
\textbf{Structure} & \textbf{Method} & \textbf{ICC(A,1)} & \textbf{Pearson \textit{r}} & \textbf{ICC(A,1)} & \textbf{Pearson \textit{r}} \\
\midrule
Hippocampus & MRI FastSurfer & 0.92 (0.91, 0.93) & 0.96 (0.95, 0.97) & 0.29 (0.19, 0.40) & 0.29 (0.20, 0.40) \\
Hippocampus & DCCC Morph & 0.11 (0.09, 0.14) & 0.26 (0.20, 0.31) & 0.01 ($-$0.04, 0.06) & 0.02 ($-$0.05, 0.07) \\
Hippocampus & DCCC Seg & 0.43 (0.38, 0.47) & 0.61 (0.54, 0.68) & 0.04 (0.01, 0.08) & 0.05 (0.02, 0.10) \\
\addlinespace[3pt]
Lateral ventricles & MRI FastSurfer & 1.00 (0.99, 1.00) & 1.00 (1.00, 1.00) & 0.96 (0.93, 0.98) & 0.96 (0.93, 0.98) \\
Lateral ventricles & DCCC Morph & 0.06 (0.05, 0.06) & 0.65 (0.61, 0.69) & 0.04 (0.03, 0.05) & 0.17 (0.12, 0.24) \\
Lateral ventricles & DCCC Seg & 0.97 (0.96, 0.98) & 0.98 (0.97, 0.99) & 0.71 (0.63, 0.78) & 0.74 (0.67, 0.80) \\
\bottomrule
\end{tabular*}
\vspace{3pt}
\begin{minipage}{\textwidth}\scriptsize
Data are estimates with 95\% confidence intervals in parentheses. Bilateral baseline volumes (mL) and annualized changes (mL/year) use the same structure-specific longitudinal complete cohort. Rows denote patient-tracer baseline observations and corresponding longitudinal pairs. Pearson \textit{r} measures linear association; ICC(A,1) measures absolute agreement. ADNI = Alzheimer's Disease Neuroimaging Initiative; ICC(A,1) = single-measure, two-way absolute-agreement intraclass correlation coefficient.
\end{minipage}
\end{table}

\begin{table}[htbp]
\centering
\caption{Effect of FP16 weight storage.}
\label{tab:s14}
\scriptsize
\setlength{\tabcolsep}{4.5pt}
\begin{tabularx}{\textwidth}{@{}Xcccccc@{}}
\toprule
\textbf{Group} & \textbf{Scans} & \textbf{Participants} & \textbf{FP32 DSC} & \textbf{FP16 DSC} & \textbf{Change} & \textbf{95\% CI} \\
\midrule
\multicolumn{7}{@{}l}{\textbf{Common 50 regions}} \\
\quad All & 629 & 384 & 0.7217 & 0.7217 & $-$0.000012 & ($-$0.000018, $-$0.000005) \\
\quad \textsuperscript{18}F-florzolotau & 7 & 7 & 0.6443 & 0.6443 & +0.000054 & ($-$0.000045, +0.000165) \\
\quad \textsuperscript{18}F-flortaucipir & 4 & 4 & 0.6640 & 0.6640 & +0.000027 & ($-$0.000054, +0.000107) \\
\quad \textsuperscript{18}F-florbetapir & 97 & 87 & 0.7064 & 0.7064 & $-$0.000027 & ($-$0.000042, $-$0.000013) \\
\quad \textsuperscript{11}C-CFT & 175 & 173 & 0.6870 & 0.6870 & $-$0.000013 & ($-$0.000025, $-$0.000003) \\
\quad \textsuperscript{18}F-FP-CIT & 32 & 31 & 0.7039 & 0.7039 & $-$0.000018 & ($-$0.000046, +0.000010) \\
\quad \textsuperscript{18}F-FDG & 293 & 288 & 0.7512 & 0.7512 & $-$0.000006 & ($-$0.000015, +0.000003) \\
\quad \textsuperscript{11}C-PiB & 21 & 20 & 0.6701 & 0.6701 & $-$0.000034 & ($-$0.000060, $-$0.000001) \\
\addlinespace[4pt]
\multicolumn{7}{@{}l}{\textbf{All 95 regions}} \\
\quad All & 629 & 384 & 0.7031 & 0.7031 & $-$0.000010 & ($-$0.000017, $-$0.000003) \\
\quad \textsuperscript{18}F-florzolotau & 7 & 7 & 0.6269 & 0.6269 & +0.000006 & ($-$0.000070, +0.000090) \\
\quad \textsuperscript{18}F-flortaucipir & 4 & 4 & 0.6466 & 0.6466 & $-$0.000017 & ($-$0.000087, +0.000043) \\
\quad \textsuperscript{18}F-florbetapir & 97 & 87 & 0.6911 & 0.6910 & $-$0.000024 & ($-$0.000038, $-$0.000009) \\
\quad \textsuperscript{11}C-CFT & 175 & 173 & 0.6648 & 0.6647 & $-$0.000015 & ($-$0.000029, $-$0.000002) \\
\quad \textsuperscript{18}F-FP-CIT & 32 & 31 & 0.6860 & 0.6859 & $-$0.000014 & ($-$0.000040, +0.000012) \\
\quad \textsuperscript{18}F-FDG & 293 & 288 & 0.7342 & 0.7342 & $-$0.000007 & ($-$0.000017, +0.000003) \\
\quad \textsuperscript{11}C-PiB & 21 & 20 & 0.6478 & 0.6478 & $-$0.000021 & ($-$0.000055, +0.000009) \\
\bottomrule
\end{tabularx}
\vspace{3pt}
\begin{minipage}{\textwidth}\scriptsize
DSC = Dice similarity coefficient; FP = floating point; CI = confidence interval. Change is FP16 minus FP32. Both arms used the same checkpoint and FP32 arithmetic (Supplementary Methods~\ref{sec:s2} and~\ref{sec:s3}). The exported network file was 119 MiB with FP32 storage and 60 MiB with FP16 storage (50\% smaller).
\end{minipage}
\end{table}

\begin{table}[htbp]
\centering
\caption{DAT clinical report agreement.}
\label{tab:s15}
\scriptsize
\setlength{\tabcolsep}{3pt}
\begin{tabularx}{\textwidth}{@{}lXccccc@{}}
\toprule
\textbf{Tracer} & \textbf{Report endpoint} & \textbf{Count, \textit{n}} & \textbf{DCCC Seg} & \textbf{DCCC Morph} & \textbf{Seg $-$ Morph} & \textbf{Raw \textit{P}} \\
\midrule
\textsuperscript{11}C-CFT & Overall DAT status, AUC & 170 & 0.97 (0.95, 0.99) & 0.97 (0.94, 0.99) & +0.003 ($-$0.010, +0.017) & .62 \\
\textsuperscript{11}C-CFT & Left DAT status, AUC & 170 & 0.97 (0.95, 0.99) & 0.97 (0.94, 0.99) & +0.005 ($-$0.008, +0.019) & .46 \\
\textsuperscript{11}C-CFT & Right DAT status, AUC & 170 & 0.97 (0.94, 0.99) & 0.96 (0.93, 0.98) & +0.010 ($-$0.005, +0.029) & .25 \\
\textsuperscript{11}C-CFT & Pooled side DAT status, AUC & 340 & 0.97 (0.95, 0.99) & 0.96 (0.93, 0.98) & +0.008 ($-$0.004, +0.023) & .26 \\
\textsuperscript{11}C-CFT & Side severity, Spearman $\rho$ & 337 & 0.75 (0.68, 0.80) & 0.73 (0.67, 0.79) & +0.011 ($-$0.006, +0.031) & .24 \\
\textsuperscript{11}C-CFT & More affected side, agreement & 20 & 19/20 (95\%) & 19/20 (95\%) & 0 percentage points & $>$~.99 \\
\addlinespace[3pt]
\textsuperscript{18}F-FP-CIT & Overall DAT status, AUC & 32 & 1.00 (1.00, 1.00) & 1.00 (0.97, 1.00) & +0.005 (0.000, +0.030) & .82 \\
\textsuperscript{18}F-FP-CIT & Left DAT status, AUC & 32 & 1.00 (1.00, 1.00) & 1.00 (1.00, 1.00) & 0.000 (0.000, 0.000) & $>$~.99 \\
\textsuperscript{18}F-FP-CIT & Right DAT status, AUC & 32 & 1.00 (1.00, 1.00) & 0.99 (0.96, 1.00) & +0.010 (0.000, +0.040) & .61 \\
\textsuperscript{18}F-FP-CIT & Pooled side DAT status, AUC & 64 & 1.00 (0.99, 1.00) & 0.99 (0.98, 1.00) & +0.005 (0.000, +0.020) & .55 \\
\textsuperscript{18}F-FP-CIT & Side severity, Spearman $\rho$ & 62 & 0.80 (0.65, 0.89) & 0.80 (0.65, 0.89) & $-$0.001 ($-$0.043, +0.040) & .96 \\
\textsuperscript{18}F-FP-CIT & More affected side, agreement & 3 & 3/3 (100\%) & 3/3 (100\%) & 0 percentage points & $>$~.99 \\
\bottomrule
\end{tabularx}
\vspace{3pt}
\begin{minipage}{\textwidth}\scriptsize
Data are estimates (95\% CI) or numerator/denominator (\%). \textsuperscript{11}C-CFT included 170 scans from 168 participants (142 positive and 28 negative scans). \textsuperscript{18}F-FP-CIT included 32 scans from 31 participants (24 positive and 8 negative scans). Five indeterminate \textsuperscript{11}C-CFT scans were excluded. Observations count scans for overall status, left status, right status, and more affected side, and individual hemispheres for pooled status and severity. Putaminal SUVr uses each method's own bilateral occipital gray-matter reference. Lower uptake indicates abnormal DAT status. AUC = area under the receiver operating characteristic curve; DAT = dopamine transporter; SUVr = standardized uptake value ratio. The Bonferroni threshold was $\alpha = .0042$ for 12 comparisons.
\end{minipage}
\end{table}

\clearpage
\section*{Supplementary Figures}

\end{document}